\documentclass[letterpaper]{article} 

\usepackage[preprint]{aaai2027} 
\usepackage[hyphens]{url} 
\usepackage{graphicx} 
\usepackage{natbib} 
\usepackage{caption} 
\usepackage{amsmath,amssymb,amsfonts}
\usepackage{booktabs}
\usepackage{multirow}
\usepackage{colortbl}
\usepackage{tabularx}

\newcommand{\na}{--}

\definecolor{categorygray}{gray}{0.94}
\definecolor{categorysquare}{gray}{0.46}
\definecolor{oursblue}{gray}{0.90}
\definecolor{headergray}{gray}{0.90}
\definecolor{rowgray}{gray}{0.96}

\newcommand{\best}[1]{\textbf{#1}}
\newcommand{\second}[1]{\underline{#1}}
\newcommand{\gain}[1]{$\uparrow$ #1}
\newcommand{\drop}[1]{\raisebox{-0.55ex}{\scriptsize\,{\color{categorysquare}\ensuremath{-#1}}}}
\newcommand{\categorylabel}[1]{%
  \strut\raisebox{0.12ex}{{\color{categorysquare}\rule{0.52em}{0.52em}}}%
  \hspace{0.55em}\textit{#1}}

\title{Remember Where It Was: Language-Indexed Spatial Memory for\\Embodied Instruction Following}

\author{
    Wen Jiang$^{1}$\equalcontrib, Meimei Zhang$^{2}$\equalcontrib,
    Meijia Chen$^{3}$\equalcontrib, Saisai Hu$^{4}$,\\
    Zexu Huang$^{5}$, Nyutian Long$^{1}$, Haoliang Zhang$^{6}$,
    Xander Zhang$^{7}$\corresponding
}
\affiliations{
    $^{1}$Independent Researcher,
    $^{2}$Amazon,
    $^{3}$Rutgers University,
    $^{4}$Pace University,\\
    $^{5}$University of Technology Sydney,
    $^{6}$University of Oklahoma,
    $^{7}$National University of Singapore
}

\begin{document}
\maketitle
\begin{abstract}
Embodied instruction following requires agents to act on language that often refers to past spatial experience, yet current agents remain fragile when objects are occluded, relocated, or described by where they used to be. 
We study how historical spatial evidence can support executable instruction grounding. 
We propose \textbf{Language-Indexed Spatial Memory} (LISM), a memory framework that links object identities, spatial relations, temporal traces, and linguistic mentions into an instruction-addressable representation. 
Historical language serves different functional roles: it may identify the object to act on, as in ``the cup that was next to the laptop,'' or specify the goal location, as in ``put it back where it was.'' 
LISM therefore retrieves relevant past states, distinguishes referent versus goal grounding, and verifies the resulting action against the current scene before execution. 
Across ALFRED, TEACh, and ReALFRED, LISM consistently improves task success over memory-free, map-centric, and retrieval-based baselines, with gains up to $7.49$ points in SR and $16.53$ points in memory--perception consistency on historical-reference evaluation. 
Effective historical grounding therefore requires spatial and semantic structure, language indexing, temporal specificity, and action awareness.
\end{abstract}

\section{Introduction}
\label{sec:introduction}

Embodied instruction following is a core capability for interactive agents that must interpret natural language, perceive physical environments, and execute temporally extended actions~\citep{gao2022dialfred,shi2024opex}. 
In domestic, assistive, and service-robot scenarios, users refer to the current scene as well as objects they previously observed, moved, or spatially associated with other entities. 
This makes robust instruction following a fundamentally historical grounding problem: an agent must connect language to evolving scene states, recover relevant past spatial evidence, and act correctly under occlusion, relocation, and partial observability.

Recent embodied-agent benchmarks and models have substantially advanced long-horizon language-conditioned interaction. 
ALFRED and TEACh formulate household instruction following as sequential navigation and manipulation under egocentric perception and linguistic supervision~\cite{shridhar2020alfred,padmakumar2022teach}, while ReALFRED extends this setting to larger and more realistic environments~\cite{kim2024realfred}. 
Subsequent agents improve subgoal execution through modular perception-policy decomposition~\cite{singh2021factorizing,pashevich2021episodic}, semantic mapping~\cite{min2022film}, persistent spatial state~\cite{blukis2022persistent}, and more recently environment feedback, object-state tracking, and replanning~\cite{kim2023capeam,kim2025pred,kim2025flare}. 
These advances establish memory and state tracking as essential ingredients for embodied language agents, especially when tasks unfold over many steps and observations.

\begin{figure*}[t]
		\centering
		\includegraphics[
		    width=\linewidth,
		    trim={19bp 69bp 370bp 44bp},
		    clip
		]{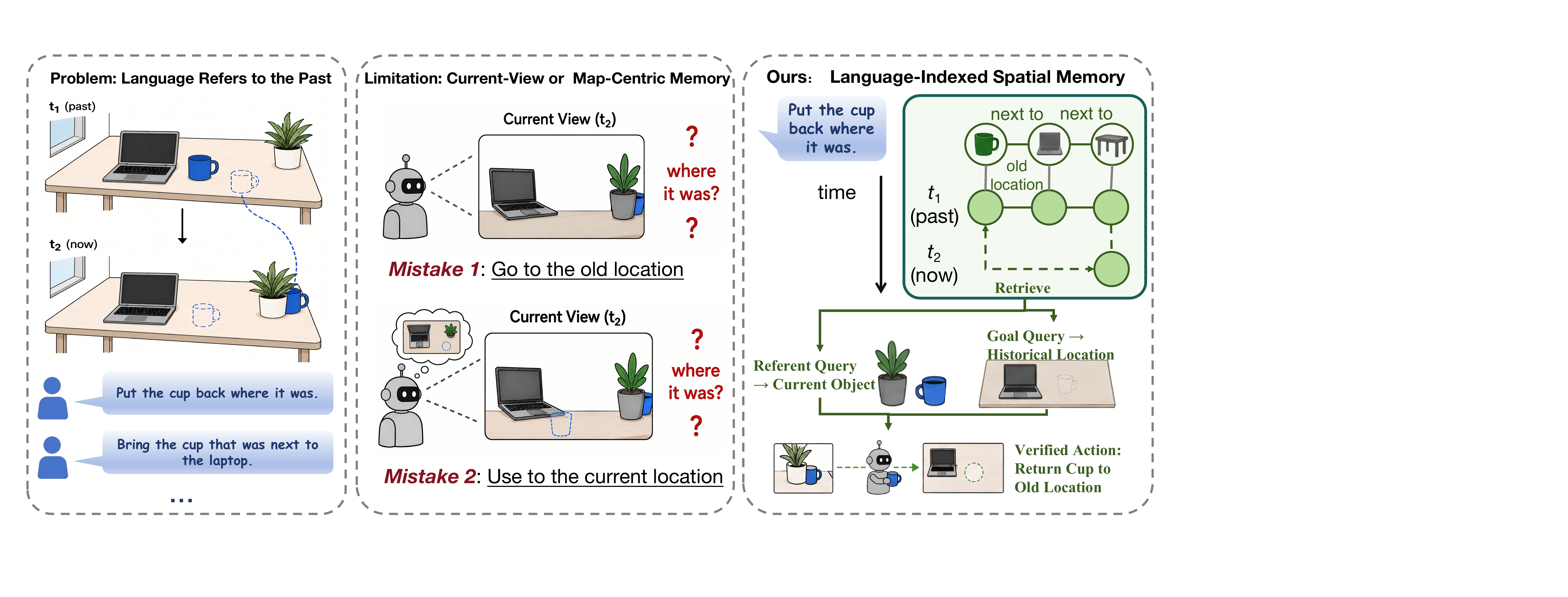}
	\caption{
Language-indexed spatial memory.
LISM enables embodied agents to retrieve past object locations and relations from language, distinguish referent versus goal grounding, and execute actions consistent with the current scene.
}
	\label{teaser}
\end{figure*}

However, existing memory mechanisms are still not organized around how language refers to past spatial experience. 
Recurrent states, semantic maps, object caches, and environment-aware memories can maintain task progress or current navigational context~\cite{min2022film,blukis2022persistent,kim2023capeam}, but they usually collapse historical references into generic memory retrieval. As shown in Fig.~\ref{teaser},
this creates a grounding ambiguity: in ``bring me the cup that was next to the laptop,'' the past relation identifies \emph{which object} to act on, whereas in ``put it back where it was,'' the past state specifies \emph{where} the action should be performed. 
Language-queryable maps and episodic retrieval systems make spatial experience more searchable~\cite{huang2023vlmaps,shafiullah2023clipfields,peng2023openscene,gu2024conceptgraphs}, but they often summarize history as an aggregated scene belief or retrieved context~\cite{yang2025threedmem,majumdar2024openeqa,xie2024embodiedrag,anwar2024remembr,hu2025tdllmmem}. 
They leave temporally specific evidence disconnected from role-correct, action-compatible grounding in the current scene.

This paper asks: \emph{How can an embodied agent use natural language to access past spatial experience while still acting correctly in the current scene?}
We propose \textbf{Language-Indexed Spatial Memory} (LISM) to give embodied agents language-conditioned access to past spatial experience while preserving compatibility with the current scene. 
LISM represents past observations as structured spatial evidence. 
LISM links object identities, spatial relations, temporal traces, and linguistic mentions; retrieves historical evidence conditioned on the instruction; distinguishes whether the retrieved history identifies a referent or specifies a goal; and verifies the resulting action against current perception. 
Memory thereby becomes an instruction-aware interface between language, history, and action.

Our contributions are summarized as follows:

\textbf{(i) Insight: historical grounding is role-dependent.}
    We identify a fundamental ambiguity in embodied instructions: historical language may specify the object to act on or the destination where an action should occur. 
    This perspective explains why current-view agents, aggregated maps, and generic retrieval memories can fail even when they store useful past evidence.

\textbf{(ii) Method: a language-indexed spatial memory for temporally grounded instruction following.}
    We introduce LISM, which organizes embodied experience into object-centric spatial histories, relation traces, and language-addressable memory entries. 
    The framework enables instructions to access past locations and relations while preserving the distinction between historical evidence used for reference resolution and historical evidence used for goal grounding.

\textbf{(iii) Capability: robust action execution under occlusion, relocation, and return-to-location commands.}
    Across embodied instruction-following settings involving out-of-view references, object relocation, and historical goal grounding, LISM improves task success, reference resolution, historical goal localization, and memory--perception consistency over memory-free, map-centric, and retrieval-based baselines.

\section{Related Work}
\label{sec:related_work}

\noindent\textbf{Long-horizon embodied instruction following.}
Embodied instruction following has evolved from benchmark construction to memory- and feedback-aware execution. ALFRED and TEACh define household instruction following as long-horizon grounding over egocentric observations, object interactions, and irreversible state changes \cite{shridhar2020alfred,padmakumar2022teach}, while ReALFRED extends this challenge to larger and more realistic multi-room environments \cite{kim2024realfred}. Later systems improve execution through perception--policy factorization \cite{singh2021factorizing}, semantic mapping \cite{min2022film}, persistent spatial state \cite{blukis2022persistent}, and LLM-based planning or replanning \cite{song2023llmplanner,kim2025flare}. Closest to ours, CAPEAM tracks object relocation and caches object locations \cite{kim2023capeam}, and PRED revises actions using online environmental feedback \cite{kim2025pred}. These methods establish the value of memory for long-horizon tasks. Their memories mainly support task progress, navigation, or relocation avoidance, leaving arbitrary past spatial relations inaccessible to language and leaving referent and goal uses of history unresolved. LISM addresses these limitations through object-centric traces, relation edges, and role-aware temporal grounding.

\noindent\textbf{Language-queryable spatial representations.}
Another line of work builds spatial representations that can be queried by language. VLMaps, CLIP-Fields, and OpenScene fuse vision-language features into 3D maps or fields for open-vocabulary object and location queries \cite{huang2023vlmaps,shafiullah2023clipfields,peng2023openscene}. ConceptGraphs further structures objects and relations as 3D scene graphs \cite{gu2024conceptgraphs}, while 3D-Mem uses compact scene-memory snapshots for embodied exploration and reasoning \cite{yang2025threedmem}. These methods make spatial memory increasingly semantic and queryable, but typically aggregate observations into a scene-level belief about what is where. They are less suited to answering what used to be where, which relation held at a specific time, or whether recalled evidence is still compatible with the current scene. LISM preserves current beliefs and historical traces, stores relations at trace time, and verifies retrieved grounding against current perception.

\noindent\textbf{Retrieval-augmented and episodic memory.}
Recent embodied memory systems replace fixed recurrent state with searchable long-term histories. OpenEQA studies embodied question answering under episodic-memory and active-exploration settings \cite{majumdar2024openeqa}, while Embodied-RAG and ReMEmbR retrieve robot experience for navigation, explanation, and long-horizon video question answering \cite{xie2024embodiedrag,anwar2024remembr}. 3DLLM-Mem further combines working-memory tokens with episodic 3D memory for spatial-temporal reasoning \cite{hu2025tdllmmem}. These systems demonstrate the value of retrieval over long histories, primarily for question answering, description generation, or context selection. LISM targets executable instruction following: retrieved memories are converted into referent or goal groundings, constrained by linguistic relations and temporal priors, and filtered by memory--perception consistency before action selection.

\section{Method}
\label{sec:method}

Language-Indexed Spatial Memory (LISM) provides an embodied instruction follower with a structured memory that makes past spatial experience directly queryable by language. Given RGB-D observations and agent poses, LISM writes object-centric spatial traces, indexes them with linguistic mentions and relations, retrieves instruction-conditioned historical evidence, grounds it as either a referent or a goal-location query, and verifies the resulting action against current perception. This separates two often-confounded cases: in ``bring me the cup that was next to the laptop'', history identifies the target object, but execution should use its current location; in ``put it back where it was'', history defines the goal location. Fig.~\ref{fig:lism_pipeline} shows the full pipeline, with implementation details in the supplementary document.

\begin{figure*}[t]
		\centering
		\includegraphics[
		    width=\linewidth,
		    trim={37bp 49bp 244bp 81bp},
		    clip
		]{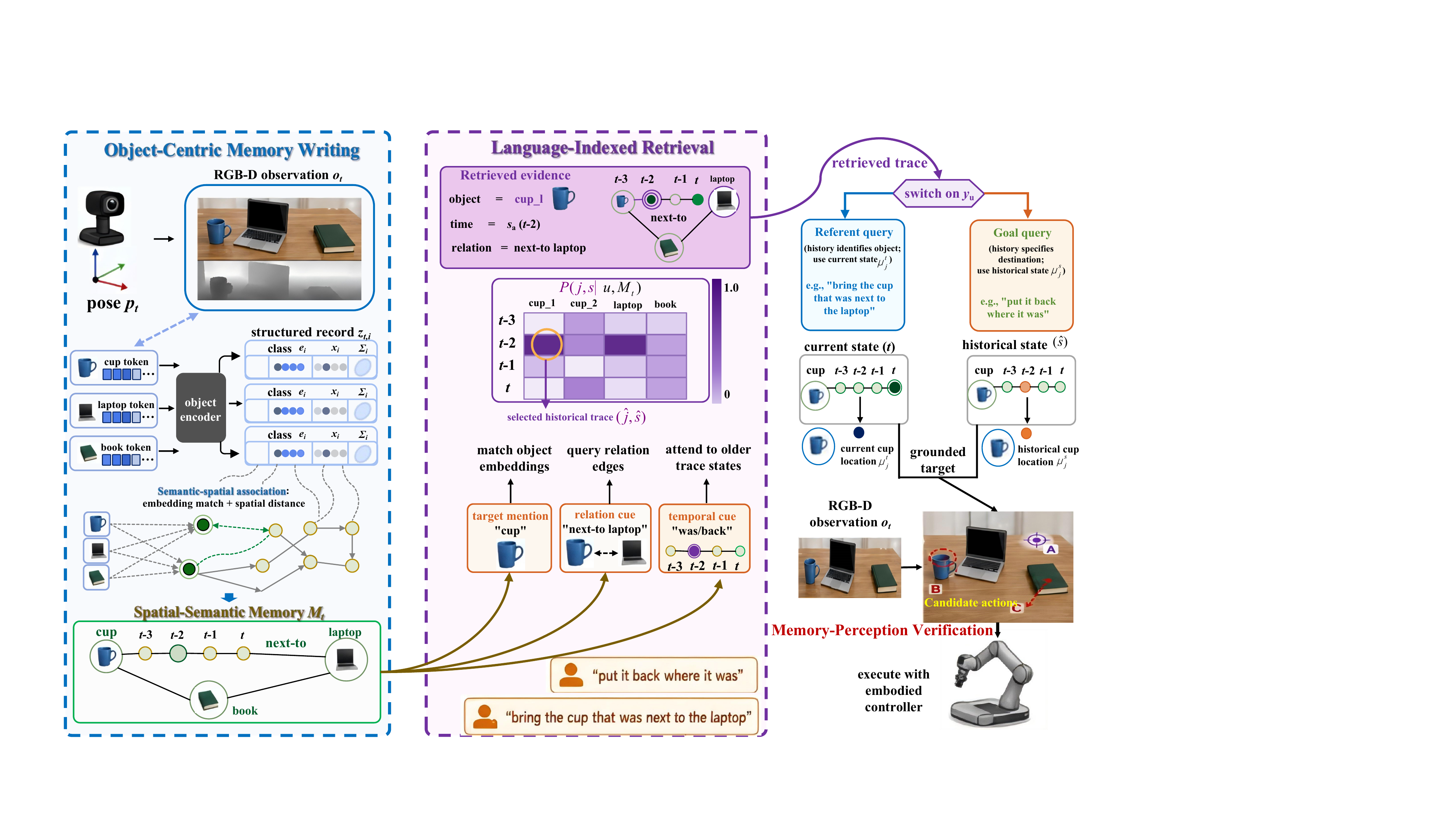}
	\caption{
Pipeline of Language-Indexed Spatial Memory. The agent writes object-centric spatial traces into memory, retrieves relevant historical states through language, grounds the instruction according to whether history identifies a referent or a goal location, and verifies the selected action against the current scene.
}
\label{fig:lism_pipeline}
\end{figure*}

\subsection{Problem Formulation}
\label{sec:problem}

The agent operates over time steps $t=1,\ldots,T$. At each step, it receives an RGB-D observation $o_t$, an agent pose $p_t\in SE(3)$, and a natural-language instruction $u=(w_1,\ldots,w_L)$. The agent maintains a memory $\mathcal M_t$ and selects a high-level action from a finite candidate set $\mathcal B_t(u)$ generated by the navigation and manipulation primitives. The central objective is to construct $\mathcal M_t$ so that language can retrieve currently visible objects, previously observed objects, historical locations, and past spatial relations.

\subsection{Object-Centric Spatial Memory}
\label{sec:object_memory}

\noindent\textbf{Memory writing.}
LISM organizes memory around persistent objects. The perception module converts the current observation into object records
\begin{equation}
    z_{t,i}
    =
    \left(
    \mathbf c_{t,i},
    \mathbf e_{t,i},
    \mathbf x_{t,i},
    \Sigma_{t,i},
    q_{t,i}
    \right),
    \qquad
    z_{t,i}\in\mathcal Z_t ,
    \label{eq:object_record_main}
\end{equation}
where $\mathbf c_{t,i}\in\Delta^{C-1}$ is the category distribution, $\mathbf e_{t,i}\in\mathbb R^d$ is a language-aligned object embedding, $\mathbf x_{t,i}\in\mathbb R^3$ is the world-coordinate position, $\Sigma_{t,i}\in\mathbb S_{++}^{3}$ is the spatial covariance, and $q_{t,i}\in[0,1]$ is the detection confidence. Coordinate construction and uncertainty estimation are specified in the supplementary document.

The memory after step $t$ is a dynamic graph $\mathcal M_t=(\mathcal V_t,\mathcal E_t,\{\mathcal H_j^t\}_{j\in\mathcal V_t})$. Each node $j\in\mathcal V_t$ denotes a persistent object identity:
\begin{equation}
    v_j^t
    =
    \left(
    \boldsymbol\mu_j^t,
    \Sigma_j^t,
    \mathbf s_j^t,
    \mathbf e_j^t,
    \mathcal U_j^t
    \right),
    \qquad
    \mathcal H_j^t
    =
    \{h_{j,s}:s\leq t\},
    \label{eq:memory_node_main}
\end{equation}
where $\boldsymbol\mu_j^t$ and $\Sigma_j^t$ are the current spatial belief, $\mathbf s_j^t$ is the semantic belief, $\mathbf e_j^t$ is the language-aligned identity embedding, $\mathcal U_j^t$ is the set of linguistic mentions associated with the node, and $\mathcal H_j^t$ is its temporal trace.

\noindent\textbf{Identity association.}
For each record $z_{t,i}$, LISM associates it with an existing node using a semantic-spatial score
\begin{equation}
\begin{aligned}
    S_{\mathrm{assoc}}(i,j)
    &=
    \alpha_{\mathrm{sem}}
    \cos(\mathbf e_{t,i},\mathbf e_j^{t-1})
    \\
    &\quad
    +
    \alpha_{\mathrm{geo}}
    \exp
    \left[
    -\frac{1}{2}
    d_{\Sigma}^{2}
    \left(
    \mathbf x_{t,i},
    \boldsymbol\mu_j^{t-1}
    \right)
    \right],
\end{aligned}
\label{eq:association_main}
\end{equation}
where $d_{\Sigma}^{2}(\mathbf x_{t,i},\boldsymbol\mu_j^{t-1})$ is the Mahalanobis distance under covariance $\Sigma_{t,i}+\Sigma_j^{t-1}$. The semantic term prevents nearby objects from being merged when their identities differ, while the spatial term stabilizes identity tracking across adjacent observations.

After association, the matched node is updated by
\begin{equation}
\begin{aligned}
    \boldsymbol\mu_j^t
    &=
    (1-\rho_x)\boldsymbol\mu_j^{t-1}
    +
    \rho_x\mathbf x_{t,i},
    \\
    \mathbf e_j^t
    &=
    \operatorname{Norm}
    \left(
    (1-\rho_e)\mathbf e_j^{t-1}
    +
    \rho_e\mathbf e_{t,i}
    \right),
    \\
    h_{j,t}
    &=
    \left(
    t,
    \boldsymbol\mu_j^t,
    \Sigma_j^t,
    \mathbf s_j^t,
    \mathbf e_j^t
    \right).
\end{aligned}
\label{eq:memory_update_main}
\end{equation}
Here, $\rho_x,\rho_e\in[0,1]$ are update rates and $\operatorname{Norm}(\cdot)$ denotes $\ell_2$ normalization. The update retains both the current state and the historical trace: when an object is moved, $\boldsymbol\mu_j^t$ tracks its current position while earlier elements of $\mathcal H_j^t$ preserve where it was.

\noindent\textbf{Relation memory.}
LISM also stores spatial relations between object traces. For nodes $j$ and $k$ observed at time $s$, a relation edge is represented as
\begin{equation}
\begin{aligned}
e_{jks}
&=
\left(
j,k,s,r_{jks},
\boldsymbol\Delta_{jk}^{s},\xi_{jks}
\right),\\
\boldsymbol\Delta_{jk}^{s}
&=
\boldsymbol\mu_j^{s}
-
\boldsymbol\mu_k^{s}.
\end{aligned}
\label{eq:relation_edge_main}
\end{equation}
where $r_{jks}\in\mathcal R$ is the predicted relation type, $\boldsymbol\Delta_{jk}^{s}$ is the relative displacement, and $\xi_{jks}\in[0,1]$ is the relation confidence. The relation classifier is described in the supplementary document.

\subsection{Language-Indexed Memory Retrieval}
\label{sec:language_retrieval_main}

Given instruction $u$, the language encoder produces a query tuple $q_u=(\boldsymbol\eta_u,\mathcal C_u,y_u,\pi_u)$. Here, $\boldsymbol\eta_u$ is the target-mention embedding, $\mathcal C_u=\{(r_m,\boldsymbol\eta_m)\}_{m=1}^{M_u}$ is the set of relation constraints, $y_u\in\{\textsc{Referent},\textsc{Goal}\}$ is the grounding role, and $\pi_u(s)$ is the temporal prior over memory times. The role separates object-identification instructions from return-location instructions.

For candidate object $j$ and historical time $s$, LISM computes
\begin{equation}
\begin{aligned}
    S_{\mathrm{ret}}(j,s;u)
    &=
    \lambda_{\mathrm{obj}}
    \cos(\boldsymbol\eta_u,\mathbf e_j^{s})
    +
    \lambda_{\mathrm{time}}
    \log \pi_u(s)
    \\
    &\quad
    -
    \lambda_{\mathrm{unc}}
    \log\det(\Sigma_j^{s})
    \\
    &\quad
    +
    \lambda_{\mathrm{rel}}
    \sum_{m=1}^{M_u}
    \max_{k\in\mathcal V_t}
    \Bigl[
    \cos(\boldsymbol\eta_m,\mathbf e_k^{s})
    \\
    &\qquad\qquad
    +
    \log P(r_m\mid j,k,s)
    \Bigr].
\end{aligned}
\label{eq:retrieval_score_main}
\end{equation}
The four terms measure target compatibility, temporal relevance, spatial reliability, and satisfaction of language-specified relations. For example, in ``the cup that was next to the laptop'', the target term retrieves cup-like objects and the relation term selects the cup whose historical trace was next to the laptop trace.

The retrieval posterior is
\begin{equation}
\begin{aligned}
P(j,s\mid u,\mathcal M_t)
&=
\frac{
\exp\left(S_{\mathrm{ret}}(j,s;u)/T_{\mathrm{ret}}\right)
}{
Z_{\mathrm{ret}}(u,\mathcal M_t)
},\\
Z_{\mathrm{ret}}(u,\mathcal M_t)
&=
\sum_{j'\in\mathcal V_t}
\sum_{s'\in\mathcal T_{j'}^t}
\exp\left(
\frac{S_{\mathrm{ret}}(j',s';u)}{T_{\mathrm{ret}}}
\right).
\end{aligned}
\label{eq:retrieval_posterior_main}
\end{equation}
where $T_{\mathrm{ret}}>0$ is the retrieval temperature and $\mathcal T_{j'}^t$ is the set of stored trace times for node $j'$. The retrieved state is $(\hat j,\hat s)=\arg\max_{j,s}P(j,s\mid u,\mathcal M_t)$.

\subsection{Historical Referent and Goal Grounding}
\label{sec:historical_grounding_main}

The retrieved state is converted into an action target according to the role $y_u$. For referent queries, history identifies which object is meant; the agent acts on the object's current state. For goal queries, history specifies the destination; the agent acts on the recalled historical state. The grounded spatial target is therefore
\begin{equation}
    \bar{\mathbf x}_t(u)
    =
    \psi_{y_u}(\hat j,\hat s,t)
    =
    \begin{cases}
    \boldsymbol\mu_{\hat j}^{t},
    & y_u=\textsc{Referent},
    \\
    \boldsymbol\mu_{\hat j}^{\hat s},
    & y_u=\textsc{Goal}.
    \end{cases}
    \label{eq:role_grounding_main}
\end{equation}
This role-conditioned grounding prevents a common failure mode: using the historical location of an object when the instruction only uses history to identify the object. The supplementary document gives the associated uncertainty used during verification.

\begin{table*}[!t]
\centering
\small
\setlength{\tabcolsep}{2.4pt}
\renewcommand{\arraystretch}{1.04}
\begin{tabularx}{\textwidth}{@{}ll*{6}{>{\centering\arraybackslash}X}@{}}
\toprule[1.2pt]
\multirow{2}{*}{\textbf{Method}}
& \multirow{2}{*}{\textbf{Backbone / LLM}}
& \multicolumn{2}{c}{\textbf{ALFRED-TU}}
& \multicolumn{2}{c}{\textbf{TEACh-EDH-U}}
& \multicolumn{2}{c}{\textbf{ReALFRED-TU}} \\
\cmidrule(lr){3-4}\cmidrule(lr){5-6}\cmidrule(l){7-8}
&
& \textbf{SR} & \textbf{GC}
& \textbf{SR} & \textbf{GC}
& \textbf{SR} & \textbf{GC} \\
\midrule[1.0pt]

\rowcolor{categorygray}
\multicolumn{8}{@{}l}{\categorylabel{Standard embodied instruction followers}} \\
Seq2Seq~\cite{shridhar2020alfred}
& LSTM+ResNet
& 0.39 & 7.03 & \na & \na & 0.00 & 3.50 \\
MOCA~\cite{singh2021factorizing}
& LSTM+Mask R-CNN
& 5.30 & 14.28 & \na & \na & 0.62 & 5.14 \\
ET~\cite{pashevich2021episodic}
& Episodic Transformer
& 8.57 & 18.56 & 7.80 & 9.10 & 0.88 & 5.98 \\
FILM~\cite{min2022film}
& SemMap+Mask R-CNN
& 24.46 & 34.75 & 10.20 & 18.30 & 2.15 & 6.56 \\
HLSM~\cite{blukis2022persistent}
& Hierarchical SemMap
& 20.27 & 30.31 & 11.97 & 19.90 & 0.49 & 4.28 \\

\midrule
\rowcolor{categorygray}
\multicolumn{8}{@{}l}{\categorylabel{Memory-, feedback-, and replanning-aware agents}} \\
CAPEAM~\cite{kim2023capeam}
& FILM+EAM
& 43.69 & 54.66 & 18.59 & 25.01 & 2.87 & 7.36 \\
PRED~\cite{kim2025pred}
& CAPEAM+GPT-4
& 46.96 & 57.35 & 21.69 & 26.83 & 5.42 & 12.49 \\
FLARE~\cite{kim2025flare}
& GPT-4
& 40.88 & 51.72 & 22.30 & 29.84 & 5.00 & 11.59 \\

\midrule
\rowcolor{categorygray}
\multicolumn{8}{@{}l}{\categorylabel{LLM/VLM-based planners}} \\
LLM-Planner~\cite{song2023llmplanner}
& GPT-3
& 13.41 & 22.89 & 9.75 & 15.35 & 1.90 & 6.33 \\
Socratic Planner~\cite{shin2024socratic}
& GPT-4
& 10.66 & 19.53 & 10.81 & 17.02 & 1.79 & 5.98 \\
Hindsight Planner~\cite{yang2024hindsight}
& GPT-3.5
& 18.77 & 28.29 & 13.12 & 20.93 & 2.59 & 8.27 \\
ThinkBot~\cite{lu2025thinkbot}
& GPT-4+ObjLoc
& 57.82 & 67.75 & 23.98 & 31.51 & 6.68 & 14.60 \\

\midrule
\rowcolor{categorygray}
\multicolumn{8}{@{}l}{\categorylabel{Language-queryable spatial / episodic memory systems under controlled execution}} \\
VLMaps~\cite{huang2023vlmaps}
& CLIP-RN50
& 22.57 & 33.22 & 14.67 & 21.02 & 3.56 & 8.76 \\
CLIP-Fields~\cite{shafiullah2023clipfields}
& CLIP-RN50
& 24.31 & 34.56 & 15.21 & 22.00 & 3.72 & 9.29 \\
OpenScene~\cite{peng2023openscene}
& OpenSeg+CLIP
& 24.90 & 36.24 & 16.57 & 22.78 & 4.38 & 10.40 \\
ConceptGraphs~\cite{gu2024conceptgraphs}
& Detic+CLIP
& 33.08 & 44.67 & 18.76 & 26.33 & 5.89 & 12.46 \\
3D-Mem~\cite{yang2025threedmem}
& LLaVA-3D-7B
& 35.32 & 46.51 & 20.50 & 27.44 & 6.34 & 13.68 \\
OpenEQA-style Memory~\cite{majumdar2024openeqa}
& GPT-4V
& 30.78 & 42.08 & 19.72 & 26.34 & 5.76 & 12.20 \\
Embodied-RAG~\cite{xie2024embodiedrag}
& GPT-4o+RAG
& 36.76 & 47.75 & 21.19 & 28.17 & 6.77 & 14.04 \\
ReMEmbR~\cite{anwar2024remembr}
& CLIP+GPT-3.5
& 31.68 & 42.94 & 18.90 & 25.14 & 6.04 & 12.97 \\
3DLLM-Mem~\cite{hu2025tdllmmem}
& LLaVA-3D-7B
& 38.43 & 49.86 & 22.60 & 30.01 & 7.52 & 15.22 \\

\midrule
\rowcolor{categorygray}
\multicolumn{8}{@{}l}{\categorylabel{Ours: Language-Indexed Spatial Memory}} \\
\rowcolor{oursblue}
LISM-FILM
& FILM
& 58.41 & 68.32
& 27.58 & 35.66
& 8.84 & 17.49 \\
\rowcolor{oursblue}
LISM-Feedback
& Qwen2-7B+PRED
& \second{60.73} & \second{70.45}
& \second{29.82} & \second{37.91}
& \second{10.63} & \second{20.08} \\
\rowcolor{oursblue}
LISM-VLM
& Qwen2.5-VL-7B
& \best{62.18} & \best{72.04}
& \best{31.47} & \best{39.22}
& \best{12.25} & \best{22.36} \\
\rowcolor{oursblue}
\multicolumn{2}{@{}l}{\small $\Delta$ over best prior}
& \gain{4.36} & \gain{4.29}
& \gain{7.49} & \gain{7.71}
& \gain{4.73} & \gain{7.14} \\

\bottomrule[1.2pt]
\end{tabularx}
\caption{Main comparison on standard embodied instruction-following benchmarks.
We report task Success Rate (SR) and Goal-Condition Success Rate (GC) on ALFRED test-unseen (ALFRED-TU),
TEACh EDH unseen, and ReALFRED test-unseen (ReALFRED-TU).
The shaded block highlights LISM, and its final row reports the absolute improvement of the strongest LISM variant over the strongest prior baseline.}
\label{tab:main_standard_results}
\end{table*}

\subsection{Memory--Perception Verification}
\label{sec:verification_main}

Historical memory is useful only when it remains compatible with the current scene. LISM therefore scores each candidate action $a\in\mathcal B_t(u)$ with an energy function:
\begin{equation}
\begin{aligned}
    E_\theta(a;u,o_t,\mathcal M_t)
    &=
    \lambda_{\mathrm{mem}} D_{\mathrm{mem}}(a,u)
    \\
    &\quad
    +
    \lambda_{\mathrm{rel}}^{E} D_{\mathrm{rel}}(a,u,\mathcal M_t)
    \\
    &\quad
    +
    \lambda_{\mathrm{scene}} D_{\mathrm{scene}}(a,o_t,p_t)
    \\
    &\quad
    -
    \lambda_{\mathrm{sup}} S_{\mathrm{ret}}(\hat j,\hat s;u).
\end{aligned}
\label{eq:verification_energy_main}
\end{equation}
Here, $D_{\mathrm{mem}}$ measures distance between the action target and $\bar{\mathbf x}_t(u)$, $D_{\mathrm{rel}}$ measures violation of instruction-specified relations, $D_{\mathrm{scene}}$ penalizes occupied and unreachable locations in the current scene, and the final term rewards actions supported by strong memory evidence. The concrete forms of these terms are given in the supplementary document.

The policy is the energy-normalized distribution
\begin{equation}
\begin{aligned}
\pi_\theta(a\mid u,o_t,\mathcal M_t)
&=
\frac{
\exp\left[-E_\theta(a;u,o_t,\mathcal M_t)\right]
}{
Z_\theta(u,o_t,\mathcal M_t)
},\\
Z_\theta(u,o_t,\mathcal M_t)
&=
\sum_{a'\in\mathcal B_t(u)}
\exp\left[-E_\theta(a';u,o_t,\mathcal M_t)\right],
\\
\tilde a_t
&=
\arg\max_{a\in\mathcal B_t(u)}
\pi_\theta(a\mid u,o_t,\mathcal M_t).
\end{aligned}
\label{eq:policy_main}
\end{equation}
The selected high-level action $\tilde a_t$ is executed by the embodied controller.

\begin{table*}[!t]
\centering
\small
\setlength{\tabcolsep}{1.8pt}
\renewcommand{\arraystretch}{1.08}
\begin{tabularx}{\textwidth}{@{}l*{6}{>{\centering\arraybackslash}X}@{}}
\toprule[1.2pt]
\textbf{Variant}
& \textbf{Avg. SR $\uparrow$}
& \textbf{HRR $\uparrow$}
& \textbf{HGL $\uparrow$}
& \textbf{Role $\uparrow$}
& \textbf{Rel-R $\uparrow$}
& \textbf{MPC $\uparrow$} \\
\midrule[1.0pt]

\rowcolor{categorygray}
\multicolumn{7}{@{}l}{\categorylabel{Full model}} \\
\rowcolor{oursblue}
\textbf{Full LISM-VLM}
& \best{35.30}
& \best{77.48}
& \best{69.36}
& \best{82.27}
& \best{75.91}
& \best{77.82} \\

\midrule
\rowcolor{categorygray}
\multicolumn{7}{@{}l}{\categorylabel{Single-factor ablations}} \\
w/o historical traces
& 29.84\drop{5.46}
& 61.92\drop{15.56}
& 51.37\drop{17.99}
& 79.86\drop{2.41}
& 58.44\drop{17.47}
& 59.73\drop{18.09} \\

w/o language indexing
& 31.12\drop{4.18}
& 65.48\drop{12.00}
& 57.89\drop{11.47}
& 76.15\drop{6.12}
& 62.08\drop{13.83}
& 64.33\drop{13.49} \\

w/o relation memory
& 32.08\drop{3.22}
& 70.36\drop{7.12}
& 60.41\drop{8.95}
& 80.91\drop{1.36}
& 49.76\drop{26.15}
& 66.84\drop{10.98} \\

w/o role-aware grounding
& 30.67\drop{4.63}
& 69.82\drop{7.66}
& 54.28\drop{15.08}
& 50.43\drop{31.84}
& 66.25\drop{9.66}
& 61.70\drop{16.12} \\

w/o memory--perception verification
& 31.85\drop{3.45}
& 75.62\drop{1.86}
& 66.74\drop{2.62}
& 81.48\drop{0.79}
& 74.10\drop{1.81}
& 58.66\drop{19.16} \\

w/o hard negative retrieval
& 32.74\drop{2.56}
& 69.74\drop{7.74}
& 62.08\drop{7.28}
& 80.95\drop{1.32}
& 67.01\drop{8.90}
& 68.31\drop{9.51} \\

map-only memory
& 31.49\drop{3.81}
& 66.55\drop{10.93}
& 55.16\drop{14.20}
& 74.82\drop{7.45}
& 60.37\drop{15.54}
& 63.12\drop{14.70} \\

short-horizon memory
& 33.06\drop{2.24}
& 70.95\drop{6.53}
& 60.68\drop{8.68}
& 81.33\drop{0.94}
& 68.92\drop{6.99}
& 69.06\drop{8.76} \\

\bottomrule[1.2pt]
\end{tabularx}
\caption{Single-factor ablation of LISM.
Avg. SR averages task SR over ALFRED-TU, TEACh-EDH-U, and ReALFRED-TU.}
\label{tab:ablation_single_factor}
\end{table*}

\subsection{Training Objective}
\label{sec:training_main}

Training uses trajectories with expert actions, object identities, historical reference states, relation labels, and role labels derived from simulator states. The objective is
\begin{equation}
    \mathcal L
    =
    \mathcal L_{\mathrm{act}}
    +
    \lambda_{\mathrm{ret}}^{L}\mathcal L_{\mathrm{ret}}
    +
    \lambda_{\mathrm{rel}}^{L}\mathcal L_{\mathrm{rel}}
    +
    \lambda_{\mathrm{role}}^{L}\mathcal L_{\mathrm{role}},
    \label{eq:training_loss_main}
\end{equation}
where $\mathcal L_{\mathrm{act}}=-\log\pi_\theta(a_t^\star\mid u,o_t,\mathcal M_t)$ trains action selection, $\mathcal L_{\mathrm{ret}}$ trains retrieval of the correct historical trace, $\mathcal L_{\mathrm{rel}}$ trains relation prediction, and $\mathcal L_{\mathrm{role}}$ trains the distinction between referent and goal grounding. Full loss definitions are provided in the supplementary document.

\section{Experiments}
\subsection{Experimental Setup}
\label{sec:exp_setup}

\paragraph{Benchmarks and metrics.}
We evaluate LISM on ALFRED~\cite{shridhar2020alfred}, TEACh~\cite{padmakumar2022teach}, and ReALFRED~\cite{kim2024realfred}, covering simulated household manipulation, dialogue-conditioned instruction following, and photorealistic long-horizon execution. 
To directly test historical grounding, we further construct a diagnostic historical-reference split from their simulator traces, including out-of-view references, object relocation, and return-to-location commands. 
We report standard task metrics, including SR, GC, PLW-SR, and PLW-GC, together with memory-specific metrics: Historical Reference Resolution (HRR), Historical Goal Localization (HGL@$\tau$), Role Accuracy, Relation Recall@K, and Memory--Perception Consistency (MPC). 
Dataset construction and metric definitions are detailed in the supplementary document.

\paragraph{Comparison protocol.}
We compare with four categories of baselines: standard instruction followers~\cite{shridhar2020alfred,singh2021factorizing,pashevich2021episodic,min2022film,blukis2022persistent}, memory- or feedback-aware embodied agents~\cite{kim2023capeam,kim2025pred,kim2025flare}, LLM/VLM-based planners~\cite{song2023llmplanner,shin2024socratic,yang2024hindsight,lu2025thinkbot}, and language-queryable spatial or episodic-memory systems~\cite{huang2023vlmaps,shafiullah2023clipfields,peng2023openscene,gu2024conceptgraphs,yang2025threedmem,majumdar2024openeqa,xie2024embodiedrag,anwar2024remembr,hu2025tdllmmem}. 
Because these methods differ in action interface and memory assumptions, we report both full-agent results and a controlled-memory comparison where all memory modules share the same detector, controller, action budget, and navigation primitive. 
The full comparison protocol is provided in the supplementary document.

\paragraph{Backbones and implementation.}
We instantiate LISM on three representative backbones: a modular FILM-style executor~\cite{min2022film}, a feedback-aware CAPEAM/PRED-style executor~\cite{kim2023capeam,kim2025pred}, and an open VLM planner based on Qwen2.5-VL or LLaVA-NeXT~\cite{bai2025qwen25vl,li2024llavanext}. 
All variants use the same object-centric memory, relation trace storage, role-aware retrieval, and memory--perception verification module. 
Implementation details, hyperparameters, hardware, and ablations are summarized in the supplementary document.

\subsection{Main Results}
\label{sec:main_results}

Table~\ref{tab:main_standard_results} summarizes the standard benchmark results.
Across ALFRED, TEACh, and ReALFRED, the three LISM variants rank first through third on every reported metric, outperforming map-centric and LLM/VLM planners across execution backbones.

Historical-reference results in the supplementary document show that LISM also outperforms spatial and episodic memories that retrieve history without modeling whether it identifies a referent or a goal.
The largest gains on HGL@0.5 and MPC indicate better recall of past locations and conversion of retrieved memory into feasible current actions.

\begin{figure}[!t]
		\centering
		\includegraphics[
		    width=\linewidth,
		    trim={174bp 24bp 380bp 20bp},
		    clip
		]{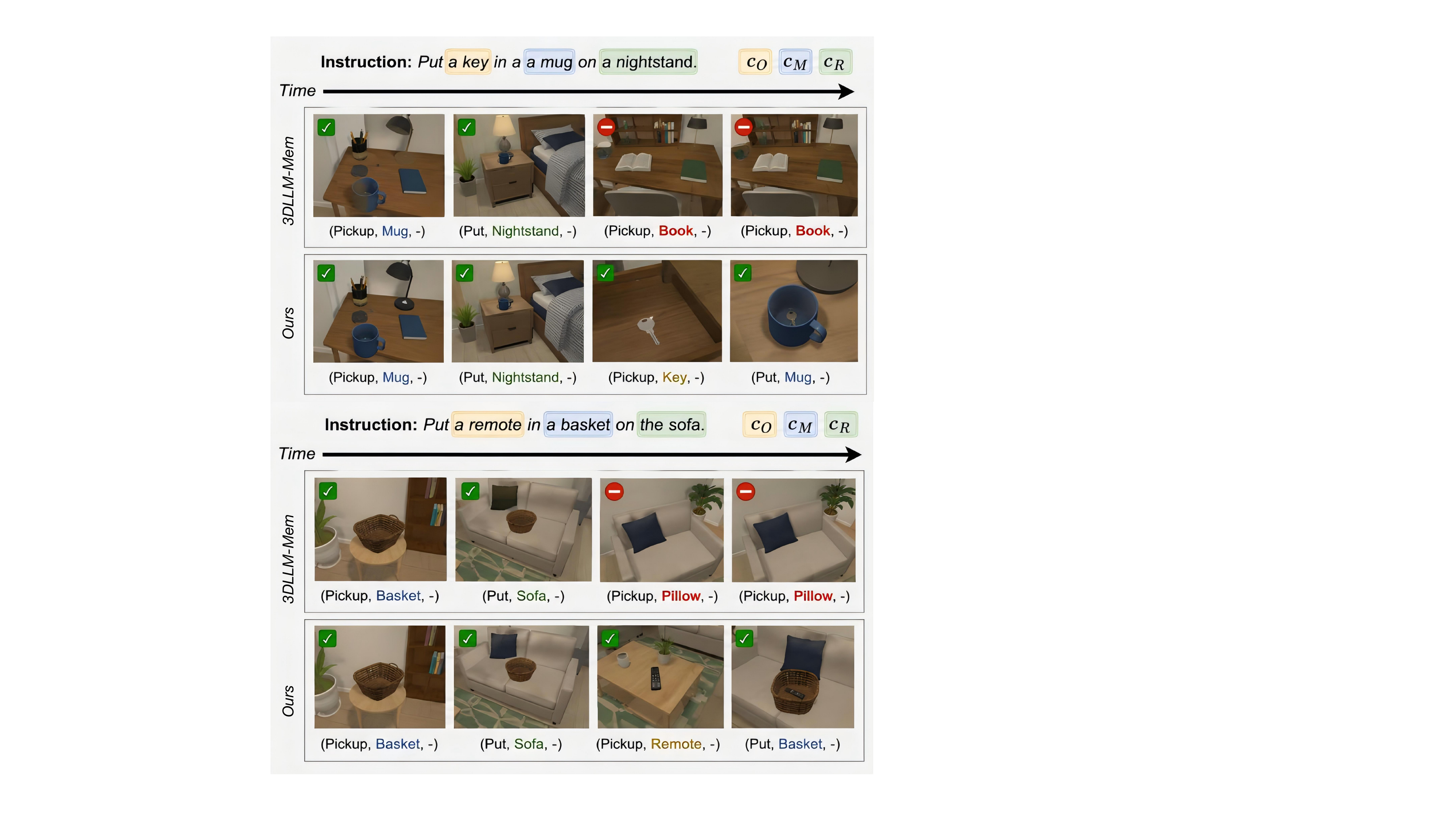}
	\caption{
    Qualitative comparison on compositional instruction execution.
    We visualize two multi-step household instructions involving an object, a movable container, and a receptacle.
    In both cases, 3DLLM-Mem completes the early sub-goals but later selects plausible distractors: \textit{book} for \textit{key} and \textit{pillow} for \textit{remote}.
    Our method maintains the correct object--container--receptacle binding across the full temporal sequence and successfully executes all sub-goals.
    Green checks indicate successful sub-goals, while red icons indicate failed sub-goals.
	    }
	    \label{fig:qualitative_comparison}
\end{figure}

\begin{figure}[!t]
    \centering
    \includegraphics[width=\linewidth]{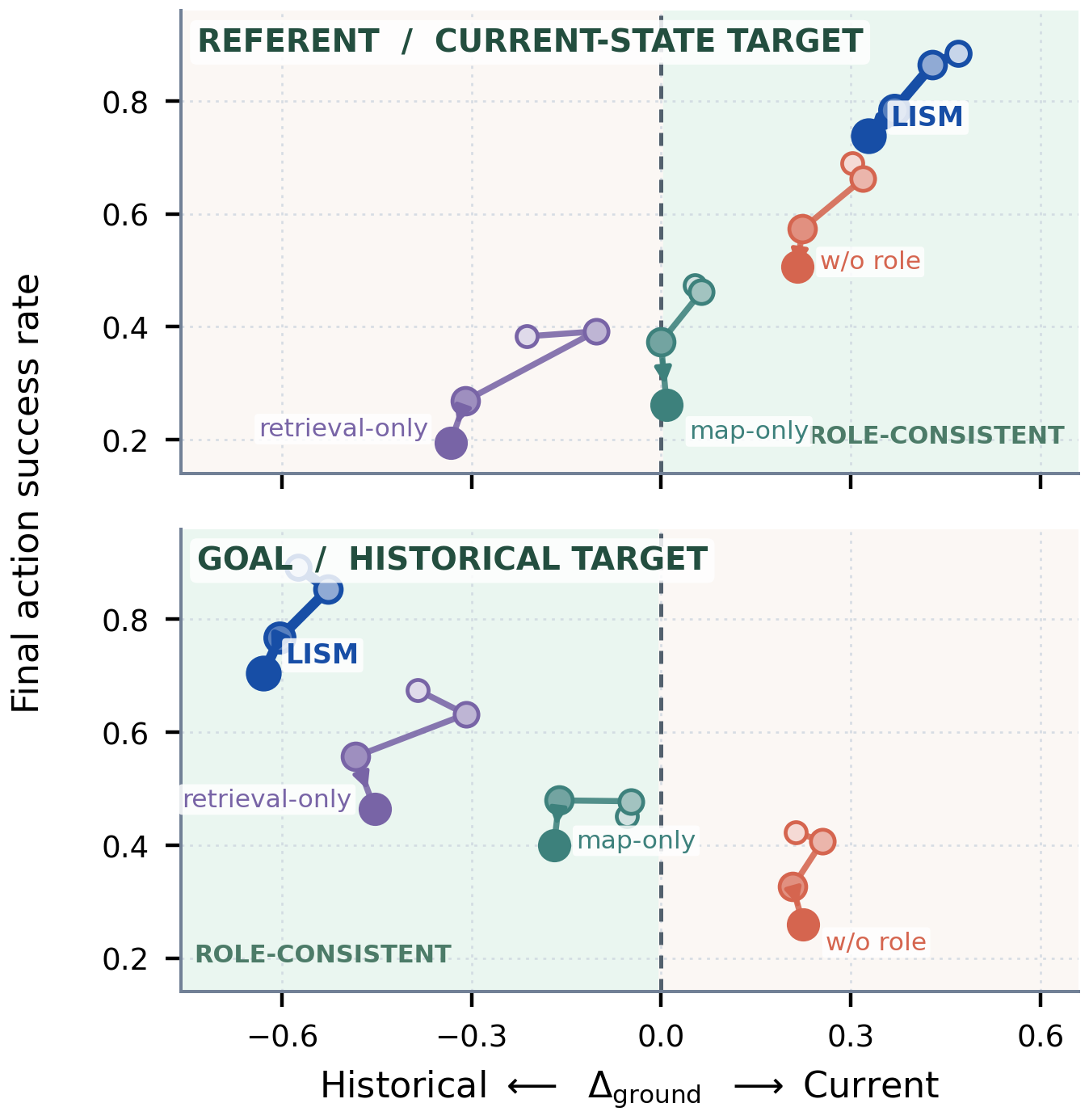}
    \caption{
    Role-conditioned grounding trajectories under increasing spatial conflict.
    Each trajectory connects episode-weighted means over four conflict ranges; marker shade darkens and arrows point from low to high conflict.
    The horizontal axis measures current-state versus historical-state grounding preference, and the vertical axis reports final action success.
    The shaded half-plane is role-consistent for each panel.
    LISM remains in the correct half-plane and degrades more slowly than the ablated variants.
    See the supplementary document for metric definitions and grouping details.
    }
    \label{fig:role_grounding_landscape}
\end{figure}

\paragraph{Qualitative analysis.}
Fig.~\ref{fig:qualitative_comparison} compares compositional instruction execution.
3DLLM-Mem completes early container/receptacle sub-goals but later drifts to plausible distractors, selecting \textit{book} for \textit{key} and \textit{pillow} for \textit{remote}. Retrieved scene memory alone therefore fails to maintain precise object--container--receptacle bindings.
Our method preserves the grounding structure across steps and completes the final object-in-container action. The completed sequences are consistent with gains from stable role-aware grounding beyond object recognition alone.

\subsection{Ablation Study}
\label{sec:ablation}

We conduct a single-factor ablation to measure the contribution of each component in LISM.
All variants use the same LISM-VLM backbone with Qwen2.5-VL-7B, and each row removes or replaces only one component from the full model.
Standard-task performance is summarized by the average task SR over ALFRED-TU, TEACh-EDH-U, and ReALFRED-TU, alongside the historical-reference metrics introduced in Section~\ref{sec:exp_setup}.

As shown in Table~\ref{tab:ablation_single_factor}, all components contribute to LISM but affect different failure modes.
Removing historical traces most strongly degrades HGL and MPC by 17.99 and 18.09 points, confirming that current-state memory cannot recover past goal locations.
Removing relation memory mainly reduces Rel-R by 26.15 points, showing that object traces alone cannot resolve relation-defined referents.
Removing role-aware grounding drops Role Accuracy from 82.27 to 50.43 and lowers HGL by 15.08 points, while removing memory--perception verification leaves retrieval metrics nearly intact but reduces MPC by 19.16 points, indicating its role in preventing stale or infeasible memory execution.
These ablations support the combined use of object-centric traces, language-indexed relations, role-aware grounding, and current-scene verification.

\subsection{Analysis: Role-Conditioned Grounding Trajectories}
\label{sec:role_grounding_landscape}

Historical language can identify \emph{which object} to act on or specify \emph{where} the action should occur, requiring distinct referent and goal grounding.
We aggregate each method--role pair over four ordered spatial-conflict ranges using episode-count weights and trace grounding preference against action success; details appear in the supplementary document.
As shown in Fig.~\ref{fig:role_grounding_landscape}, LISM remains on the current-state side for \textsc{Referent} instructions and the historical-state side for \textsc{Goal} instructions while its success declines more slowly than the alternatives.
The stable role-consistent path under increasing memory--current conflict shows that LISM converts retrieved historical evidence into the correct action target.
Role separation persists under increasing conflict.
Ablations exhibit distinct directional failures.
\mbox{Without role-aware grounding}, \textsc{Goal} stays current-state, revealing a current-view bias; retrieval-only memory pushes \textsc{Referent} toward historical-state execution without role interpretation; map-only memory remains near the boundary because spatial aggregation weakens temporal specificity.

\section{Conclusion}
\label{sec:conclusion}

This paper studied historical spatial grounding in embodied instruction following, where agents must connect language to the current scene and to previously observed objects, relations, and locations. 
We introduced Language-Indexed Spatial Memory, which makes past spatial experience addressable by language, distinguishes whether historical evidence specifies a referent or a goal, and verifies the resulting grounding against current perception before execution. 

Across evaluations, converting temporally specific memory into role-correct, action-compatible grounding accounts for the gains; additional stored experience alone does not.
LISM treats memory as an active interface between language, history, and control. Future work can extend this interface to longer-horizon, dialogue-rich, and dynamically changing human--robot interaction.

\bibliography{paper}

\clearpage
\appendix

\onecolumn
\pagenumbering{arabic}
\begingroup
\centering
\vspace*{1.0cm}
\setlength{\fboxsep}{6pt}
\renewcommand{\arraystretch}{1.32}
\newcommand{\appcontentsgroup}[2]{%
  \noindent\colorbox{headergray}{%
    \parbox{\dimexpr\linewidth-2\fboxsep\relax}{%
      \strut\textbf{#1}\hfill\textbf{\pageref{#2}}}}%
  \par\vspace{0.35em}%
}
\begin{minipage}{0.88\textwidth}
\noindent
{\fontsize{17}{19}\selectfont\bfseries Appendix Contents}
\hfill
{\small\color{categorysquare}\textsc{Page Guide}}

\vspace{0.35em}
\noindent\textcolor{categorysquare}{\rule{\textwidth}{1.2pt}}
\vspace{0.9em}
\begin{minipage}[t]{0.485\textwidth}
\appcontentsgroup{Technical Details}{app:lism_details}
\begin{tabularx}{\linewidth}{@{\hspace{0.8em}}>{\raggedright\arraybackslash}X@{\hspace{0.8em}}>{\color{categorysquare}}r@{}}
Coordinate Construction and Spatial Uncertainty & \pageref{app:coordinate_construction} \\
Memory Node Creation and Trace Update & \pageref{app:memory_update_details} \\
Relation Classification & \pageref{app:relation_classifier} \\
Instruction Query Construction & \pageref{app:query_construction} \\
Role-Aware Grounding Uncertainty & \pageref{app:grounding_uncertainty} \\
Memory--Perception Verification & \pageref{app:verification_terms} \\
Training Objectives & \pageref{app:training_details}
\end{tabularx}
\end{minipage}
\hfill
\begin{minipage}[t]{0.485\textwidth}
\appcontentsgroup{Experimental Details}{app:exp_details}
\begin{tabularx}{\linewidth}{@{\hspace{0.8em}}>{\raggedright\arraybackslash}X@{\hspace{0.8em}}>{\color{categorysquare}}r@{}}
Benchmarks and Metrics & \pageref{app:benchmarks_metrics} \\
Comparison Protocol & \pageref{app:comparison_protocol} \\
Backbones and Implementation Details & \pageref{app:implementation_details} \\
Ablation Protocol & \pageref{app:ablation_protocol} \\
Role-Conditioned Grounding Trajectory Protocol & \pageref{app:role_landscape_details}
\end{tabularx}

\vspace{0.7em}
\appcontentsgroup{Additional Experimental Results}{app:additional_results}
\begin{tabularx}{\linewidth}{@{\hspace{0.8em}}>{\raggedright\arraybackslash}X@{\hspace{0.8em}}>{\color{categorysquare}}r@{}}
Full Historical-Reference Grounding Results & \pageref{app:full_historical_grounding} \\
Memory-Age Sensitivity & \pageref{sec:memory_age_sensitivity} \\
Memory--Perception Conflict Analysis & \pageref{sec:memory_perception_conflict_volcano}
\end{tabularx}
\end{minipage}
\end{minipage}
\par
\endgroup
\twocolumn

\section{Technical Details}
\label{app:lism_details}

\subsection{Coordinate Construction and Spatial Uncertainty}
\label{app:coordinate_construction}

For each detected object mask $\mathcal P_{t,i}$, the 3D object position is obtained by back-projecting its depth pixels into the world frame:
\begin{equation}
    \mathbf x_{t,i}
    =
    \frac{1}{|\mathcal P_{t,i}|}
    \sum_{\mathbf r\in\mathcal P_{t,i}}
    T(p_t)
    K^{-1}
    D_t(\mathbf r)
    \begin{bmatrix}
    r_x\\
    r_y\\
    1
    \end{bmatrix},
    \label{eq:appendix_backprojection}
\end{equation}
where $\mathbf r=(r_x,r_y)$ is a pixel, $D_t(\mathbf r)$ is its depth, $K$ is the camera intrinsic matrix, and $T(p_t)$ maps camera coordinates to world coordinates. Let
\[
    \mathbf y_{t,i}(\mathbf r)
    =
    T(p_t)
    K^{-1}
    D_t(\mathbf r)
    \begin{bmatrix}
    r_x\\
    r_y\\
    1
    \end{bmatrix}.
\]
The spatial covariance of the object record is estimated as
\begin{equation}
\begin{aligned}
\Sigma_{t,i}
&=
\frac{1}{|\mathcal P_{t,i}|}
\sum_{\mathbf r\in\mathcal P_{t,i}}
\left(
\mathbf y_{t,i}(\mathbf r)-\mathbf x_{t,i}
\right)
\\
&\quad\times
\left(
\mathbf y_{t,i}(\mathbf r)-\mathbf x_{t,i}
\right)^\top
+
\epsilon_{\Sigma} I_3.
\end{aligned}
\label{eq:appendix_covariance}
\end{equation}
where $\epsilon_{\Sigma}>0$ ensures positive definiteness.

\subsection{Memory Node Creation and Trace Update}
\label{app:memory_update_details}

For object record $z_{t,i}$, the associated memory node is
\[
    j^\star(i)
    =
    \arg\max_{j\in\mathcal V_{t-1}}
    S_{\mathrm{assoc}}(i,j).
\]
A new node is created when $\max_j S_{\mathrm{assoc}}(i,j)<\delta_{\mathrm{new}}$. The new node is initialized as
\[
\begin{aligned}
\boldsymbol\mu_j^t &= \mathbf x_{t,i}, &\qquad
\Sigma_j^t &= \Sigma_{t,i}, \\
\mathbf s_j^t &= \mathbf c_{t,i}, &\qquad
\mathbf e_j^t &= \mathbf e_{t,i}.
\end{aligned}
\]
For an existing node, the covariance and semantic belief are updated by
\begin{equation}
\begin{aligned}
\Sigma_j^t
&=
(1-\rho_{\Sigma})\Sigma_j^{t-1}
+
\rho_{\Sigma}\Sigma_{t,i}, \\[4pt]
\mathbf s_j^t
&=
(1-\rho_s)\mathbf s_j^{t-1}
+
\rho_s\mathbf c_{t,i}.
\end{aligned}
\label{eq:appendix_cov_sem_update}
\end{equation}
The mention set $\mathcal U_j^t$ is updated with noun phrases whose embeddings have cosine similarity above $\delta_{\mathrm{alias}}$ with $\mathbf e_j^t$. These mentions provide additional language keys for later retrieval.

\subsection{Relation Classification}
\label{app:relation_classifier}

For each pair of memory nodes $(j,k)$ observed at time $s$, the relation distribution is computed from relative geometry and semantic states:
\begin{equation}
\begin{aligned}
\mathbf f_{jks}
&=
\begin{bmatrix}
\boldsymbol\Delta_{jk}^{s}\\
\|\boldsymbol\Delta_{jk}^{s}\|_2\\
\mathbf s_j^{s}\\
\mathbf s_k^{s}
\end{bmatrix},
\\
P(r\mid j,k,s)
&=
\operatorname{softmax}_{r\in\mathcal R}
\left(
W_{\mathrm{rel}}\mathbf f_{jks}
+\mathbf b_{\mathrm{rel}}
\right).
\end{aligned}
\label{eq:appendix_relation_classifier}
\end{equation}
The predicted relation and confidence are
\begin{align}
    r_{jks}
    &=
    \arg\max_{r\in\mathcal R}P(r\mid j,k,s), \\
    \xi_{jks}
    &=
    \max_{r\in\mathcal R}P(r\mid j,k,s).
\end{align}
The relation edge $e_{jks}$ is inserted into $\mathcal E_t$ when $\xi_{jks}\geq\delta_{\mathrm{rel}}$.

\subsection{Instruction Query Construction}
\label{app:query_construction}

The instruction encoder produces a sentence representation $\mathbf h_u=f_{\mathrm{lang}}(u)$. Four heads derive the target embedding, grounding role, temporal prior, and relation constraints:
\begin{align}
    \boldsymbol\eta_u
    &=
    \operatorname{Norm}(W_{\eta}\mathbf h_u), \\
    P(y_u\mid u)
    &=
    \operatorname{softmax}(W_y\mathbf h_u+\mathbf b_y).
    \label{eq:appendix_query_heads}
\end{align}
The predicted role is $y_u=\arg\max_y P(y\mid u)$, where $y\in\{\textsc{Referent},\textsc{Goal}\}$. The temporal prior over trace time $s$ is
\begin{align}
    \pi_u(s)
    &=
    \frac{
    \exp
    \left(
    \mathbf w_{\pi}^{\top}
    \sigma
    \left(
    W_{\pi}
    [\mathbf h_u; a_s]
    +
    \mathbf b_{\pi}
    \right)
    \right)
    }{
    \sum_{s'\leq t}
    \exp
    \left(
    \mathbf w_{\pi}^{\top}
    \sigma
    \left(
    W_{\pi}
    [\mathbf h_u; a_{s'}]
    +
    \mathbf b_{\pi}
    \right)
    \right)
    }, \\
    a_s&=\frac{t-s}{t}.
    \label{eq:appendix_temporal_prior}
\end{align}
Here, $a_s$ is the normalized age of a memory trace and $\sigma(\cdot)$ is a nonlinear activation. Relation constraints are represented as $\mathcal C_u=\{(r_m,\boldsymbol\eta_m)\}_{m=1}^{M_u}$, where $r_m$ is the predicted relation type and $\boldsymbol\eta_m$ is the embedding of its anchor mention.

\subsection{Role-Aware Grounding Uncertainty}
\label{app:grounding_uncertainty}

The grounded target uncertainty used in verification follows the same role as Eq.~\eqref{eq:role_grounding_main}:
\begin{equation}
    \bar{\Sigma}_t(u)
    =
    \begin{cases}
    \Sigma_{\hat j}^{t},
    & y_u=\textsc{Referent},
    \\
    \Sigma_{\hat j}^{\hat s},
    & y_u=\textsc{Goal}.
    \end{cases}
    \label{eq:appendix_grounding_uncertainty}
\end{equation}
For top-$K$ retrieval, the target and covariance are computed as posterior-weighted estimates:
\begin{align}
    \bar{\mathbf x}_t^{K}(u)
    &=
    \sum_{(j,s)\in\Omega_K}
    \tilde P(j,s\mid u,\mathcal M_t)
    \psi_{y_u}(j,s,t), \\
    \tilde P(j,s\mid u,\mathcal M_t)
    &=
    \frac{P(j,s\mid u,\mathcal M_t)}
    {\sum_{(j',s')\in\Omega_K}P(j',s'\mid u,\mathcal M_t)} ,
    \label{eq:appendix_topk_grounding}
\end{align}
where $\Omega_K$ denotes the top-$K$ retrieved traces.
The retriever returns the candidate set specified in Table~\ref{tab:lism_hyperparams}, and the grounding module applies this estimate to the highest-scoring trace ($K=1$).

\subsection{Memory--Perception Verification}
\label{app:verification_terms}

Each candidate action $a\in\mathcal B_t(u)$ has a spatial target $\mathbf x(a)$ and an action type. The memory-consistency term in Eq.~\eqref{eq:verification_energy_main} is
\begin{equation}
\begin{aligned}
D_{\mathrm{mem}}(a,u)
&=
\left(
\mathbf x(a)-\bar{\mathbf x}_t(u)
\right)^{\top}
\\
&\quad
\bar{\Sigma}_t(u)^{-1}
\left(
\mathbf x(a)-\bar{\mathbf x}_t(u)
\right).
\end{aligned}
\label{eq:appendix_dmem}
\end{equation}

For relation constraints $\mathcal C_u=\{(r_m,\boldsymbol\eta_m)\}_{m=1}^{M_u}$, the anchor node for constraint $m$ is
\[
    k_m^\star
    =
    \arg\max_{k\in\mathcal V_t}
    \cos(\boldsymbol\eta_m,\mathbf e_k^t).
\]
The relation-consistency term is
\begin{equation}
    D_{\mathrm{rel}}(a,u,\mathcal M_t)
    =
    \sum_{m=1}^{M_u}
    d_{r_m}
    \left(
    \mathbf x(a),
    \boldsymbol\mu_{k_m^\star}^{t}
    \right),
    \label{eq:appendix_drel}
\end{equation}
where $d_{r_m}$ is a relation-specific geometric penalty. For \texttt{next-to}, the penalty is
\[
    d_{\texttt{next-to}}(\mathbf x,\mathbf z)
    =
    \left(
    \|\mathbf x-\mathbf z\|_2-d_{\texttt{next}}
    \right)^2 .
\]
For \texttt{on}, the penalty combines horizontal alignment and vertical offset:
\[
    d_{\texttt{on}}(\mathbf x,\mathbf z)
    =
    \|
    \mathbf x_{xy}-\mathbf z_{xy}
    \|_2^2
    +
    \left(
    x_z-z_z-h_{\texttt{on}}
    \right)^2 .
\]

The scene-feasibility term is
\begin{align}
    D_{\mathrm{scene}}(a,o_t,p_t)
    &=
    \lambda_{\mathrm{occ}}'
    \ell_{\mathrm{occ}}(\mathbf x(a),o_t) \\
    &\quad +
    \lambda_{\mathrm{reach}}'
    \ell_{\mathrm{reach}}(\mathbf x(a),p_t),
    \label{eq:appendix_dscene}
\end{align}
with
\[
    \ell_{\mathrm{occ}}(\mathbf x,o_t)
    =
    -\log
    \left(
    1-O_t(\mathbf x)+\epsilon
    \right),
\]
where $O_t(\mathbf x)\in[0,1]$ is the current occupancy probability. The reachability penalty is the normalized path cost from pose $p_t$ to $\mathbf x(a)$ on the current navigation graph.

\subsection{Training Objectives}
\label{app:training_details}

The action loss is
\begin{equation}
    \mathcal L_{\mathrm{act}}
    =
    -
    \log
    \pi_\theta
    \left(
    a_t^\star
    \mid
    u,o_t,\mathcal M_t
    \right).
    \label{eq:appendix_action_loss}
\end{equation}
The retrieval loss trains the model to select the supervised historical object-time pair $(j^\star,s^\star)$:
\begin{equation}
    \mathcal L_{\mathrm{ret}}
    =
    -
    \log
    P(j^\star,s^\star\mid u,\mathcal M_t).
    \label{eq:appendix_retrieval_loss}
\end{equation}
The relation loss is the cross-entropy over relation labels:
\begin{equation}
    \mathcal L_{\mathrm{rel}}
    =
    -
    \sum_{(j,k,s)}
    \log
    P(r_{jks}^{\star}\mid j,k,s).
    \label{eq:appendix_relation_loss}
\end{equation}
The role loss is
\begin{equation}
    \mathcal L_{\mathrm{role}}
    =
    -
    \log
    P(y_u^\star\mid u),
    \label{eq:appendix_role_loss}
\end{equation}
where $y_u^\star\in\{\textsc{Referent},\textsc{Goal}\}$ is derived from the instruction annotation and simulator state. Hard negative traces for $\mathcal L_{\mathrm{ret}}$ are sampled from the same scene and share either the target category or the relation anchor with the positive trace, which forces retrieval to distinguish fine-grained historical references.

\section{Experimental Details}
\label{app:exp_details}

\subsection{Benchmarks and Metrics}
\label{app:benchmarks_metrics}

\paragraph{Benchmark coverage.}
We use three established embodied instruction-following benchmarks and one diagnostic historical-reference split. 
Table~\ref{tab:benchmark_summary} summarizes their roles in our evaluation.

\begin{table*}[t]
\centering
\small
\begin{tabular}{@{}p{0.15\linewidth}p{0.28\linewidth}p{0.28\linewidth}p{0.20\linewidth}@{}}
\toprule
\textbf{Benchmark} & \textbf{Task setting} & \textbf{Why it is used} & \textbf{Main metrics} \\
\midrule
ALFRED~\cite{shridhar2020alfred} 
& Long-horizon household navigation and manipulation in AI2-THOR. 
& Standard benchmark for grounded household instruction following; widely used by FILM, HLSM, CAPEAM, PRED, and FLARE-style agents. 
& SR, GC, PLW-SR, PLW-GC. \\

TEACh~\cite{padmakumar2022teach} 
& Dialogue-conditioned embodied task execution. 
& Tests whether memory can index task instructions together with dialogue-derived object mentions and spatial references. 
& SR, GC, trajectory-length-weighted metrics. \\

ReALFRED~\cite{kim2024realfred} 
& ALFRED-style tasks in photorealistic scanned environments. 
& Evaluates robustness under larger, visually more realistic, and more challenging multi-room environments. 
& SR, GC, PLW-SR, PLW-GC. \\

Historical-reference split 
& Diagnostic split derived from ALFRED, TEACh, and ReALFRED traces. 
& Directly tests whether the agent can ground language to past object locations, past relations, and displaced entities. 
& HRR, HGL@$\tau$, Role-Acc, Rel-R@K, MPC. \\
\bottomrule
\end{tabular}
\caption{Benchmark coverage. The first three benchmarks measure standard embodied instruction-following performance; the historical-reference split isolates the failure mode targeted by LISM.}
\label{tab:benchmark_summary}
\end{table*}

\paragraph{ALFRED.}
ALFRED~\cite{shridhar2020alfred} provides high-level goals, low-level language instructions, expert trajectories, object states, and executable interaction tasks in AI2-THOR. 
We evaluate on validation seen, validation unseen, and the official test splits when test-server evaluation is available. 
Unless otherwise stated, the agent receives the high-level task instruction and egocentric RGB-D observations. 
For baselines that require low-level instructions, we report their native setting separately and do not mix it with high-level-only results.

\paragraph{TEACh.}
TEACh~\cite{padmakumar2022teach} provides commander--follower dialogues for household tasks. 
For non-dialogue baselines, we follow the common practice of flattening the dialogue history into an instruction context. 
For LISM, dialogue mentions are additionally inserted into the memory alias set when they can be grounded to object categories, attributes, or spatial relations. 
This tests whether language-indexed memory can use both direct commands and dialogue-derived references.

\paragraph{ReALFRED.}
ReALFRED~\cite{kim2024realfred} follows the ALFRED task format but uses photorealistic scanned environments. 
We use it to test whether historical spatial traces remain useful when visual grounding and navigation are harder than in synthetic AI2-THOR scenes. 
All methods are evaluated with the same interaction API and maximum step budget.

\paragraph{Historical-reference split.}
The historical-reference split is a diagnostic protocol derived from established benchmarks. 
It is generated from existing trajectories by identifying episodes where the correct decision depends on a past spatial state. 
We include three broad scenario families:
\begin{itemize}
    \item \textbf{Out-of-view reference:} the referred object was previously observed but is no longer visible, e.g., ``bring the cup that was next to the laptop.''
    \item \textbf{Object relocation:} the object has moved after being observed, so the agent must distinguish its current position from its historical position.
    \item \textbf{Return-to-location command:} the historical location itself is the target, e.g., ``put it back where it was.''
\end{itemize}
Episodes are filtered so that the current RGB frame alone is insufficient to solve the instruction. 
We use simulator states only to construct labels and evaluate metrics; the agent does not receive ground-truth historical states at test time.

\paragraph{Standard task metrics.}
For an episode $i$, let $\mathcal G_i$ be the set of goal conditions, $\hat{\mathcal G}_i$ the achieved goal conditions, $L_i$ the executed trajectory length, and $L_i^\star$ the expert trajectory length. 
We use the standard embodied instruction-following metrics:
\begin{equation}
    \mathrm{SR}
    =
    \frac{1}{N}
    \sum_{i=1}^{N}
    \mathbf{1}[\hat{\mathcal G}_i=\mathcal G_i],
\end{equation}
\begin{equation}
    \mathrm{GC}
    =
    \frac{1}{N}
    \sum_{i=1}^{N}
    \frac{
    |\hat{\mathcal G}_i|
    }{
    |\mathcal G_i|
    },
\end{equation}
\begin{equation}
    \mathrm{PLW\mbox{-}SR}
    =
    \frac{1}{N}
    \sum_{i=1}^{N}
    \mathbf{1}[\hat{\mathcal G}_i=\mathcal G_i]
    \min
    \left(
    \frac{L_i^\star}{L_i},
    1
    \right),
\end{equation}
\begin{equation}
    \mathrm{PLW\mbox{-}GC}
    =
    \frac{1}{N}
    \sum_{i=1}^{N}
    \frac{
    |\hat{\mathcal G}_i|
    }{
    |\mathcal G_i|
    }
    \min
    \left(
    \frac{L_i^\star}{L_i},
    1
    \right).
\end{equation}

\paragraph{Historical Reference Resolution.}
For referent-style instructions, let $j_i^\star$ be the ground-truth object identity referred to by the historical phrase and $\hat j_i$ be the retrieved object. 
We define:
\begin{equation}
    \mathrm{HRR}
    =
    \frac{1}{N_{\mathrm{ref}}}
    \sum_{i=1}^{N_{\mathrm{ref}}}
    \mathbf{1}[\hat j_i=j_i^\star].
\end{equation}
HRR measures whether the memory retrieves the correct historical referent, independent of downstream manipulation success.

\paragraph{Historical Goal Localization.}
For goal-style instructions, let $\mathbf x_i^\star$ be the ground-truth historical goal location and $\hat{\mathbf x}_i$ be the predicted goal location. 
We report:
\begin{equation}
    \mathrm{HGL}@\tau
    =
    \frac{1}{N_{\mathrm{goal}}}
    \sum_{i=1}^{N_{\mathrm{goal}}}
    \mathbf{1}
    [
    \|\hat{\mathbf x}_i-\mathbf x_i^\star\|_2 \leq \tau
    ],
\end{equation}
where $\tau\in\{0.25\mathrm{m},0.50\mathrm{m},1.00\mathrm{m}\}$. 
For receptacle-based goals, we additionally report receptacle-level HGL, where a prediction is correct if it falls on the same receptacle instance as the ground-truth historical location.

\paragraph{Role Accuracy.}
A central claim of LISM is that historical language can play two different roles: it can identify the object to act on or specify the goal location. 
Let $y_i^\star\in\{\textsc{Referent},\textsc{Goal}\}$ be the ground-truth role and $\hat y_i$ be the predicted role. 
We define:
\begin{equation}
    \mathrm{Role\mbox{-}Acc}
    =
    \frac{1}{N}
    \sum_{i=1}^{N}
    \mathbf{1}[\hat y_i=y_i^\star].
\end{equation}

\paragraph{Relation Recall.}
For instructions containing a historical spatial relation, let $(j_i^\star,k_i^\star,s_i^\star,r_i^\star)$ denote the target object, anchor object, memory time, and relation type. 
Given the top-$K$ retrieved relation tuples $\Omega_i^K$, we define:
\begin{equation}
    \mathrm{Rel\mbox{-}R}@K
    =
    \frac{1}{N_{\mathrm{rel}}}
    \sum_{i=1}^{N_{\mathrm{rel}}}
    \mathbf{1}
    [
    (j_i^\star,k_i^\star,s_i^\star,r_i^\star)
    \in
    \Omega_i^K
    ].
\end{equation}

\paragraph{Memory--Perception Consistency.}
Historical memory may become stale after object relocation or scene changes. 
We therefore measure whether the selected action is supported by both retrieved memory and current perception:
\begin{equation}
    \mathrm{MPC}
    =
    \frac{1}{N}
    \sum_{i=1}^{N}
    \mathbf{1}
    [
    a_i \models \mathcal C_i^{\mathrm{mem}}
    \wedge
    a_i \models \mathcal C_i^{\mathrm{cur}}
    ],
\end{equation}
where $\mathcal C_i^{\mathrm{mem}}$ denotes recalled memory constraints and $\mathcal C_i^{\mathrm{cur}}$ denotes current-scene feasibility constraints. 
MPC penalizes both stale-memory execution and memory-ignoring behavior.

\subsection{Comparison Protocol}
\label{app:comparison_protocol}

\paragraph{Baseline groups.}
We organize baselines into four groups, as shown in Table~\ref{tab:baseline_groups}. 
This grouping separates methods that solve full instruction following from methods that primarily provide spatial memory or retrieval.

\begin{table*}[t]
\centering
\small
\begin{tabular}{p{0.20\linewidth}p{0.48\linewidth}p{0.22\linewidth}}
\toprule
\textbf{Group} & \textbf{Methods} & \textbf{Primary purpose} \\
\midrule
Standard instruction followers 
& Seq2Seq, Seq2Seq+PM~\cite{shridhar2020alfred}, MOCA-style factorized agents~\cite{singh2021factorizing}, ET~\cite{pashevich2021episodic}, FILM~\cite{min2022film}, HLSM~\cite{blukis2022persistent} 
& Test against classical embodied instruction-following pipelines. \\

Memory/feedback-aware agents 
& CAPEAM~\cite{kim2023capeam}, PRED~\cite{kim2025pred}, FLARE~\cite{kim2025flare} 
& Compare against recent agents that explicitly use environmental state, memory, feedback, or replanning. \\

LLM/VLM planners 
& LLM-Planner~\cite{song2023llmplanner}, Socratic Planner~\cite{shin2024socratic}, Hindsight Planner~\cite{yang2024hindsight}, ThinkBot~\cite{lu2025thinkbot} 
& Test whether prompting and planning alone can resolve historical spatial references. \\

Spatial/episodic-memory systems 
& VLMaps~\cite{huang2023vlmaps}, CLIP-Fields~\cite{shafiullah2023clipfields}, OpenScene~\cite{peng2023openscene}, ConceptGraphs~\cite{gu2024conceptgraphs}, 3D-Mem~\cite{yang2025threedmem}, OpenEQA-style memory~\cite{majumdar2024openeqa}, Embodied-RAG~\cite{xie2024embodiedrag}, ReMEmbR~\cite{anwar2024remembr}, 3DLLM-Mem~\cite{hu2025tdllmmem} 
& Test whether language-queryable maps or retrieval memories can be converted into executable historical goals. \\
\bottomrule
\end{tabular}
\caption{Baseline groups used in the comparison. Methods with different assumptions are evaluated under both native and controlled protocols when applicable.}
\label{tab:baseline_groups}
\end{table*}

\paragraph{Full-agent evaluation.}
For full embodied instruction-following agents with released checkpoints or code, we evaluate them under their native perception, planning, and execution pipeline. 
This setting reflects each method's end-to-end ability but may conflate memory quality with detector accuracy, planner design, controller robustness, and action representation.

\paragraph{Controlled-memory evaluation.}
For memory-centric methods, we isolate the memory component from the execution stack. 
Each method receives the same RGB-D observations, detected object proposals, agent poses, and instruction text. 
Its output is converted into one of three standardized targets: an object identity, a 3D location, or a relation-grounded object-location pair. 
The same low-level controller then executes the predicted target. 
This protocol isolates memory quality from controller design in the HRR, HGL@$\tau$, Rel-R@K, and MPC comparisons.

\paragraph{LLM/VLM planner evaluation.}
For LLM/VLM-based planners, we use the same prompt template, same number of few-shot examples, same detected object list, same scene summary, and same replanning budget. 
When a baseline originally assumes privileged object lists or manually written scene descriptions, we provide all methods with the same automatically generated object and relation summary. 
Closed-source models, if used, are reported only as an auxiliary reference; the main comparison uses open-weight models for reproducibility.

\paragraph{Fairness constraints.}
Across all controlled comparisons, we fix:
\begin{itemize}
    \item the maximum number of action steps per episode;
    \item the object detector and segmentation module;
    \item the depth input and camera pose stream;
    \item the navigation primitive and interaction primitive;
    \item the memory construction horizon;
    \item the number of retrieved candidates passed to the controller;
    \item the random seeds and validation splits.
\end{itemize}
For methods that do not naturally support historical traces, we provide them with the same observation history but do not modify their internal representation beyond the official or reproducible implementation.

\subsection{Backbones and Implementation Details}
\label{app:implementation_details}

\paragraph{Backbone variants.}
We instantiate LISM on three backbones that cover modular, feedback-aware, and VLM-based executors:
\begin{itemize}
    \item \textbf{LISM-FILM:} LISM is attached to a FILM-style modular executor~\cite{min2022film}, pairing language-indexed historical memory with a strong semantic-map-based instruction follower.
    \item \textbf{LISM-Feedback:} LISM is integrated into a CAPEAM/PRED-style feedback-aware executor~\cite{kim2023capeam,kim2025pred}, combining historical memory with online environmental feedback and pre-emptive action revision.
    \item \textbf{LISM-VLM:} LISM is paired with an open VLM planner based on Qwen2.5-VL or LLaVA-NeXT~\cite{bai2025qwen25vl,li2024llavanext}, combining explicit spatial memory with strong multimodal reasoning.
\end{itemize}

\paragraph{Perception.}
The main setting uses predicted perception. 
We use Grounding-DINO~\cite{liu2023grounding} for open-vocabulary object proposals and SAM~2~\cite{ravi2024sam2} for object masks. 
Each object mask is back-projected into world coordinates using RGB-D observations, camera intrinsics, and agent pose. 
The object centroid and covariance are computed from the back-projected mask points. 
Simulator masks and ground-truth object identities are used only in the oracle-perception ablation.

\paragraph{Memory construction.}
At each time step, LISM writes object-level records into memory. 
Each record contains an object category distribution, a language-aligned embedding, a 3D position, spatial uncertainty, detection confidence, and optional linguistic mentions. 
Object identity association is based on the semantic-spatial score defined in the main method. 
If the best association score is below $\delta_{\mathrm{new}}$, a new node is created. 
Otherwise, the existing node is updated while preserving its historical trace. 
Relation edges are inserted when the relation confidence exceeds $\delta_{\mathrm{rel}}$.

\paragraph{Language indexing.}
Instruction text is parsed into target mentions, relation anchors, temporal expressions, and grounding role candidates. 
Target and anchor mentions are encoded with CLIP text embeddings~\cite{radford2021learning} for modular agents and with the VLM text encoder for LISM-VLM. 
The role head predicts whether the historical phrase functions as a referent constraint or a goal-location constraint. 
This prediction determines whether the policy acts on the object's current state or on its retrieved historical state.

\paragraph{Training objective.}
Only LISM-specific modules are trained: the memory encoder, retrieval scorer, relation head, role head, and verification energy weights. 
The pretrained object detector, segmentation model, and low-level controller are frozen in the main experiments. 
Training uses the loss in Eq.~\eqref{eq:training_loss_main}, including action prediction, retrieval supervision, relation classification, and role prediction. 
Hard negatives are sampled from the same scene and share either the target category or the relation anchor with the positive memory trace.

\begin{table}[t]
\centering
\small
\begin{tabular}{lc}
\toprule
\textbf{Hyperparameter} & \textbf{Default value} \\
\midrule
Optimizer & AdamW \\
Learning rate & $1\times10^{-4}$ \\
Weight decay & $1\times10^{-2}$ \\
Batch size & $16$ \\
Retrieval temperature $T_{\mathrm{ret}}$ & $0.07$ \\
Retrieval top-$K$ & $5$ \\
Association threshold $\delta_{\mathrm{new}}$ & $0.55$ \\
Alias threshold $\delta_{\mathrm{alias}}$ & $0.60$ \\
Relation threshold $\delta_{\mathrm{rel}}$ & $0.40$ \\
Maximum memory horizon & full episode \\
Seeds & $\{42,123,2025\}$ \\
\bottomrule
\end{tabular}
\caption{Default LISM hyperparameters.}
\label{tab:lism_hyperparams}
\end{table}

\paragraph{Hardware and runtime.}
All main experiments are run on NVIDIA A100 GPUs. 
The modular LISM-FILM and LISM-Feedback variants can be trained on one A100 or one RTX A6000-class GPU. 
The VLM variant uses multi-GPU inference when using 7B-scale multimodal models. 

\subsection{Ablation Protocol}
\label{app:ablation_protocol}

We evaluate the following ablations:
\begin{itemize}
    \item \textbf{w/o historical traces:} only the current object state is kept, removing past locations.
    \item \textbf{w/o relation memory:} relation edges are removed from retrieval.
    \item \textbf{w/o role grounding:} the model does not distinguish referent-style and goal-style historical language.
    \item \textbf{w/o verification:} retrieved memory is directly executed without checking current-scene feasibility.
    \item \textbf{map-only memory:} object traces are replaced by an aggregated semantic map.
    \item \textbf{oracle perception:} simulator object masks and identities are used to isolate memory reasoning from perception errors.
    \item \textbf{short-horizon memory:} memory is truncated to the most recent $H$ steps to test sensitivity to long-term recall.
    \item \textbf{no hard negatives:} retrieval is trained without category-sharing or anchor-sharing hard negatives.
\end{itemize}

\paragraph{Reporting.}
All results are averaged over three seeds. 
We report mean $\pm$ standard deviation for standard benchmarks. 
For the historical-reference split, we additionally report bootstrap 95\% confidence intervals over episodes. 
When comparing LISM to the strongest controlled-memory baseline, we use paired tests over the same evaluation episodes.

\subsection{Role-Conditioned Grounding Trajectory Protocol}
\label{app:role_landscape_details}
This analysis tests whether a model uses historical language according to its functional role.
For \textsc{Referent}-style instructions, such as ``bring the cup that was next to the laptop,'' the historical relation should identify the target object, while the action should be grounded at the object's current location.
For \textsc{Goal}-style instructions, such as ``put it back where it was,'' the recalled historical state itself defines the destination.

\paragraph{Grounding-preference score.}
For each grouped evaluation unit, we compare two candidate actions: $a_{\mathrm{cur}}$, grounded at the object's current state, and $a_{\mathrm{hist}}$, grounded at the recalled historical state.
We define the grounding-preference score as
\begin{equation}
    \Delta_{\mathrm{ground}}
    =
    \pi_\theta(a_{\mathrm{cur}} \mid u,o_t,\mathcal M_t)
    -
    \pi_\theta(a_{\mathrm{hist}} \mid u,o_t,\mathcal M_t).
    \label{eq:role_landscape_delta_ground}
\end{equation}
A positive value indicates preference for current-state grounding, which is role-consistent for \textsc{Referent} instructions; a negative value indicates preference for historical-state grounding, which is role-consistent for \textsc{Goal} instructions.

\paragraph{Memory--current spatial conflict.}
To measure how costly role confusion is, we compute the spatial discrepancy between the current and recalled states of the retrieved object:
\begin{equation}
    d_{\mathrm{conflict}}
    =
    \left\|
    \boldsymbol\mu_{j}^{t}
    -
    \boldsymbol\mu_{j}^{s}
    \right\|_2 ,
    \label{eq:role_landscape_conflict}
\end{equation}
where $j$ is the retrieved object identity and $s$ is the retrieved historical time.
A larger $d_{\mathrm{conflict}}$ means that the object's current and historical locations differ substantially, making it more important to choose the correct grounding role.

\paragraph{Grouping protocol and visualization.}
Evaluation units are grouped by method, role type, instruction family, memory-age bucket, and spatial-conflict bucket.
For Fig.~\ref{fig:role_grounding_landscape}, we aggregate over instruction families and memory-age buckets within each method--role--conflict combination, weighting every mean by its episode count.
Each method therefore yields a four-point trajectory, ordered from $0$--$0.4$\,m to $>1.5$\,m conflict.
Marker shade darkens and arrows point with increasing conflict; the horizontal coordinate is $\Delta_{\mathrm{ground}}$, and the vertical coordinate is final action success.
The right half-plane is role-consistent for \textsc{Referent} instructions, whereas the left half-plane is role-consistent for \textsc{Goal} instructions.

\paragraph{Interpretation.}
A desirable model should keep the \textsc{Referent} trajectory on the current-state side and the \textsc{Goal} trajectory on the historical-state side while retaining success as $d_{\mathrm{conflict}}$ grows.
LISM satisfies both criteria, linking its gains to role-correct conversion of retrieved memory into action targets.
The ablated variant without role-aware grounding leaves the \textsc{Goal} trajectory on the current-state side, consistent with a referent-like bias.
Retrieval-only memory shows the opposite failure mode by placing the \textsc{Referent} trajectory on the historical-state side, while map-only memory remains close to the decision boundary due to weaker temporal specificity.

\section{Additional Experimental Results}
\label{app:additional_results}

\subsection{Full Historical-Reference Grounding Results}
\label{app:full_historical_grounding}

\begin{table*}[t]
\centering
\small
\setlength{\tabcolsep}{2.8pt}
\begin{tabular}{@{}ll||ccccc@{}}
\toprule[1.2pt]
\rowcolor{headergray}
\textbf{Method} 
& \textbf{Backbone / LLM} 
& \textbf{HRR} 
& \textbf{HGL@0.5} 
& \textbf{Role-Acc} 
& \textbf{Rel-R@5} 
& \textbf{MPC} \\
\midrule[1.0pt]

\multicolumn{7}{@{}l}{\textit{Standard embodied instruction followers}} \\
\rowcolor{rowgray}
Seq2Seq~\cite{shridhar2020alfred} 
& LSTM+ResNet 
& 12.31 & 5.42 & 47.18 & 8.14 & 9.73 \\
MOCA~\cite{singh2021factorizing} 
& LSTM+Mask R-CNN 
& 18.64 & 8.75 & 49.63 & 11.38 & 13.22 \\
\rowcolor{rowgray}
ET~\cite{pashevich2021episodic} 
& Episodic Transformer 
& 24.87 & 11.63 & 52.84 & 14.21 & 16.48 \\
FILM~\cite{min2022film} 
& SemMap+Mask R-CNN 
& 31.42 & 19.76 & 55.73 & 21.64 & 25.91 \\
\rowcolor{rowgray}
HLSM~\cite{blukis2022persistent} 
& Hierarchical SemMap 
& 36.93 & 24.28 & 57.82 & 25.37 & 30.14 \\

\midrule
\multicolumn{7}{@{}l}{\textit{Memory-, feedback-, and replanning-aware agents}} \\
\rowcolor{rowgray}
CAPEAM~\cite{kim2023capeam} 
& FILM+EAM 
& 46.18 & 32.74 & 60.46 & 34.82 & 40.57 \\
PRED~\cite{kim2025pred} 
& CAPEAM+GPT-4 
& 49.54 & 35.13 & 62.39 & 38.66 & 45.18 \\
\rowcolor{rowgray}
FLARE~\cite{kim2025flare} 
& GPT-4 
& 48.17 & 33.62 & 64.81 & 36.04 & 43.69 \\

\midrule
\multicolumn{7}{@{}l}{\textit{LLM/VLM-based planners}} \\
\rowcolor{rowgray}
LLM-Planner~\cite{song2023llmplanner} 
& GPT-3 
& 28.72 & 15.21 & 56.64 & 18.47 & 20.83 \\
Socratic Planner~\cite{shin2024socratic} 
& GPT-4 
& 32.08 & 17.94 & 61.33 & 20.72 & 25.06 \\
\rowcolor{rowgray}
Hindsight Planner~\cite{yang2024hindsight} 
& GPT-3.5 
& 35.77 & 22.61 & 63.17 & 24.86 & 29.55 \\
ThinkBot~\cite{lu2025thinkbot} 
& GPT-4+ObjLoc 
& 53.42 & 38.74 & 66.12 & 41.93 & 48.31 \\

\midrule
\multicolumn{7}{@{}l}{\textit{Language-queryable spatial / episodic memory systems under controlled execution}} \\
\rowcolor{rowgray}
VLMaps~\cite{huang2023vlmaps} 
& CLIP-RN50 
& 42.73 & 34.92 & 54.17 & 35.21 & 37.56 \\
CLIP-Fields~\cite{shafiullah2023clipfields} 
& CLIP-RN50 
& 43.51 & 36.08 & 53.84 & 36.47 & 39.16 \\
\rowcolor{rowgray}
OpenScene~\cite{peng2023openscene} 
& OpenSeg+CLIP 
& 48.63 & 40.24 & 56.72 & 42.29 & 43.86 \\
ConceptGraphs~\cite{gu2024conceptgraphs} 
& Detic+CLIP 
& 56.86 & 46.82 & 59.43 & 50.71 & 51.24 \\
\rowcolor{rowgray}
3D-Mem~\cite{yang2025threedmem} 
& LLaVA-3D-7B 
& 59.47 & 49.28 & 61.08 & 53.76 & 54.63 \\
OpenEQA-style Memory~\cite{majumdar2024openeqa} 
& GPT-4V 
& 55.36 & 45.91 & 64.32 & 48.17 & 50.12 \\
\rowcolor{rowgray}
Embodied-RAG~\cite{xie2024embodiedrag} 
& GPT-4o+RAG 
& 61.74 & 52.36 & 65.61 & 56.28 & 58.49 \\
ReMEmbR~\cite{anwar2024remembr} 
& CLIP+GPT-3.5 
& 58.88 & 49.94 & 63.71 & 54.12 & 55.37 \\
\rowcolor{rowgray}
3DLLM-Mem~\cite{hu2025tdllmmem} 
& LLaVA-3D-7B 
& 63.76 & 55.61 & 67.42 & 59.84 & 61.29 \\

\midrule
\multicolumn{7}{@{}l}{\textit{Ours: Language-Indexed Spatial Memory}} \\
\rowcolor{oursblue}
LISM-FILM 
& FILM 
& 70.86 & 62.14 & 76.38 & 68.17 & 70.52 \\
\rowcolor{oursblue}
LISM-Feedback 
& Qwen2-7B+PRED 
& \second{74.23} & \second{65.79} & \second{79.06} & \second{72.64} & \second{74.31} \\
\rowcolor{oursblue}
LISM-VLM 
& Qwen2.5-VL-7B 
& \best{77.48} & \best{69.36} & \best{82.27} & \best{75.91} & \best{77.82} \\
\rowcolor{oursblue}
\multicolumn{2}{@{}l||}{\small $\Delta$ over best prior}
& \gain{13.72} & \gain{13.75} & \gain{14.85} & \gain{16.07} & \gain{16.53} \\

\bottomrule[1.2pt]
\end{tabular}
\caption{Full historical-reference grounding results.
HRR measures correct retrieval of the historically referred object; HGL@0.5 measures whether the recalled goal location is within $0.5$m of the ground truth; Role-Acc measures whether the model distinguishes \textsc{Referent} from \textsc{Goal} historical language; Rel-R@5 measures relation-level retrieval recall; MPC measures whether the selected action is consistent with both retrieved memory and current perception.
The shaded gain row reports the absolute improvement of the strongest LISM variant over the strongest prior baseline.}
\label{tab:app_main_memory_results}
\end{table*}

Table~\ref{tab:app_main_memory_results} provides the full comparison on the historical-reference split.
This evaluation isolates whether an agent can retrieve past spatial evidence, distinguish the role of historical language, and convert memory into an executable action under the current scene.
We report Historical Reference Resolution (HRR), Historical Goal Localization (HGL@0.5), Role Accuracy, relation-level retrieval recall (Rel-R@5), and Memory--Perception Consistency (MPC).
Compared with standard instruction followers, memory-aware agents, LLM/VLM planners, and language-queryable spatial or episodic memory systems, LISM achieves consistent improvements across all metrics.
The especially large gains on Role-Acc, Rel-R@5, and MPC reflect the contributions of role-aware grounding and memory--perception verification in addition to retrieval.

The strongest prior baseline is 3DLLM-Mem on all five metrics, showing that episodic 3D memory already provides strong historical retrieval.
LISM-VLM improves over it by $13.72$ HRR, $13.75$ HGL@0.5, $14.85$ Role-Acc, $16.07$ Rel-R@5, and $16.53$ MPC.
The consistent margin reflects the combined value of temporally specific relations, functional-role inference for historical language, and verification that retrieved memory remains actionable in the current scene.

\subsection{Memory-Age Sensitivity}
\label{sec:memory_age_sensitivity}

We assess whether an agent can use memories that are no longer recent.
The historical-reference split is stratified by \emph{memory age}, defined as the number of interaction steps between the time when the relevant object relation or location was last observed and the time when the instruction is issued.
We group episodes into six age buckets: $[1,5]$, $[6,10]$, $[11,20]$, $[21,40]$, $[41,80]$, and $>80$ steps.
For each bucket, we report HRR, HGL@0.5, MPC, and task SR.
We compare LISM-VLM against three representative baselines: a current-view VLM planner, a map-only memory variant, and a retrieval-only memory variant without role-aware grounding and verification.

\begin{figure*}[t]
    \centering
    \includegraphics[width=\textwidth]{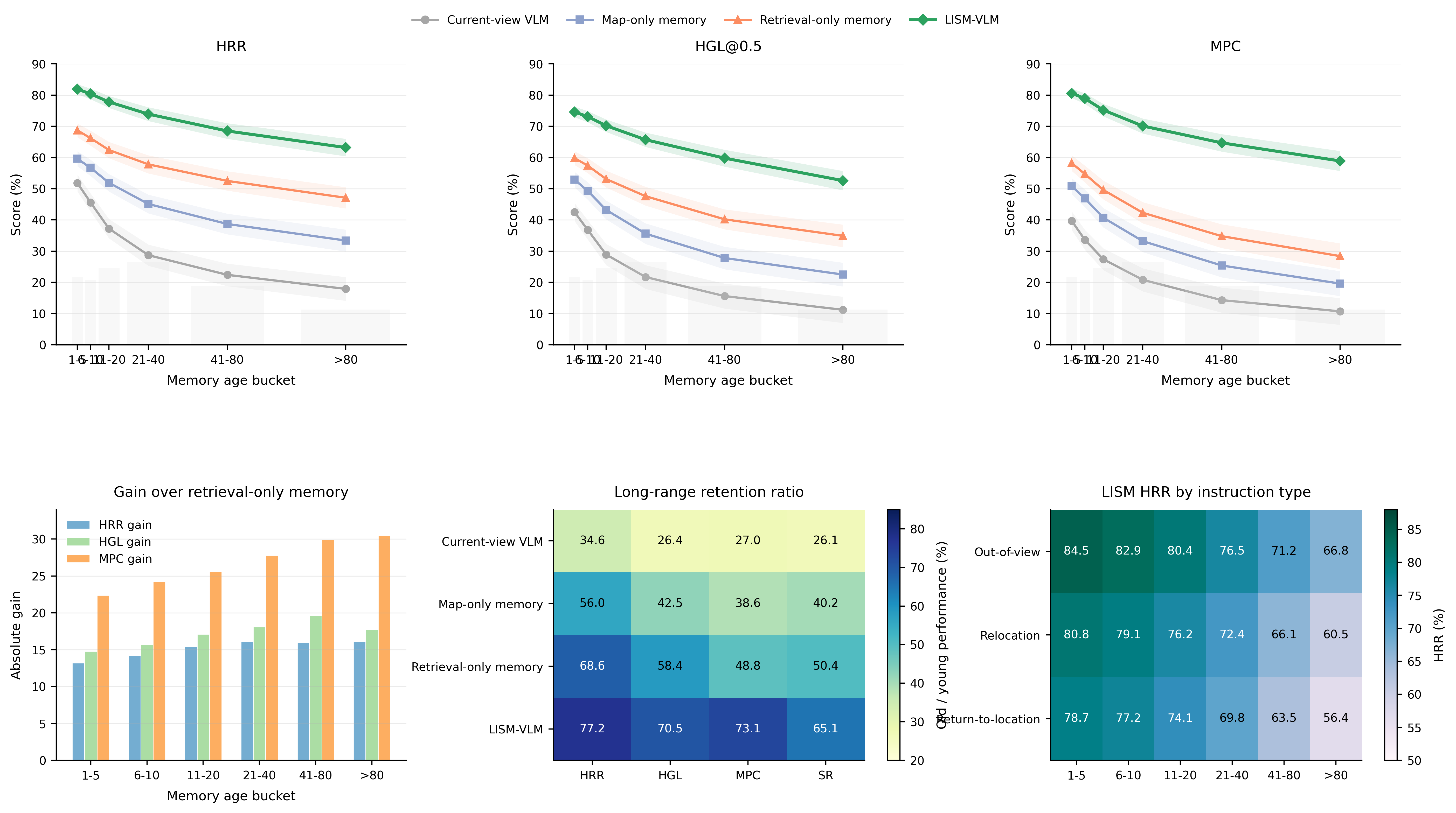}
    \caption{
    Memory age sensitivity.
    We group historical-reference episodes by the age of the required memory.
    LISM degrades more slowly than current-view, map-only, and retrieval-only variants as memory age increases.
    The upper row shows metric curves with confidence bands, while the lower row visualizes bucket-level gains and per-type robustness.
    }
    \label{fig:memory_age_sensitivity}
\end{figure*}

As shown in Fig.~\ref{fig:memory_age_sensitivity}, performance declines with memory age for every method, but at different rates.
The current-view VLM planner declines rapidly once the relevant evidence is outside the recent observation window, with HRR dropping from 51.8 at $[1,5]$ steps to 17.9 at $>80$ steps.
Map-only memory is more stable than the current-view planner, yet its HGL@0.5 and MPC decline sharply for old memories. Aggregated spatial maps preserve coarse object presence but lose temporally specific locations.
Retrieval-only memory maintains higher HRR, yet its MPC remains substantially lower than LISM, especially after 40 steps. Retrieval alone is insufficient when recalled states must be checked against current perception.
LISM preserves the strongest long-range performance: at $>80$ steps, it still achieves 63.2 HRR, 52.6 HGL@0.5, and 58.9 MPC.
These results support historical instruction following based on temporally indexed traces, language-conditioned retrieval, correct role assignment, and verification that recalled evidence remains actionable.

\subsection{Memory--Perception Conflict Analysis}
\label{sec:memory_perception_conflict_volcano}

Historical memory can become stale after object relocation, occlusion, or scene change.
The memory--perception verification module determines whether recalled evidence remains executable in the current scene.
We evaluate this behavior with a conflict-conditioned volcano analysis.

\begin{figure*}[t]
    \centering
    \includegraphics[width=\textwidth]{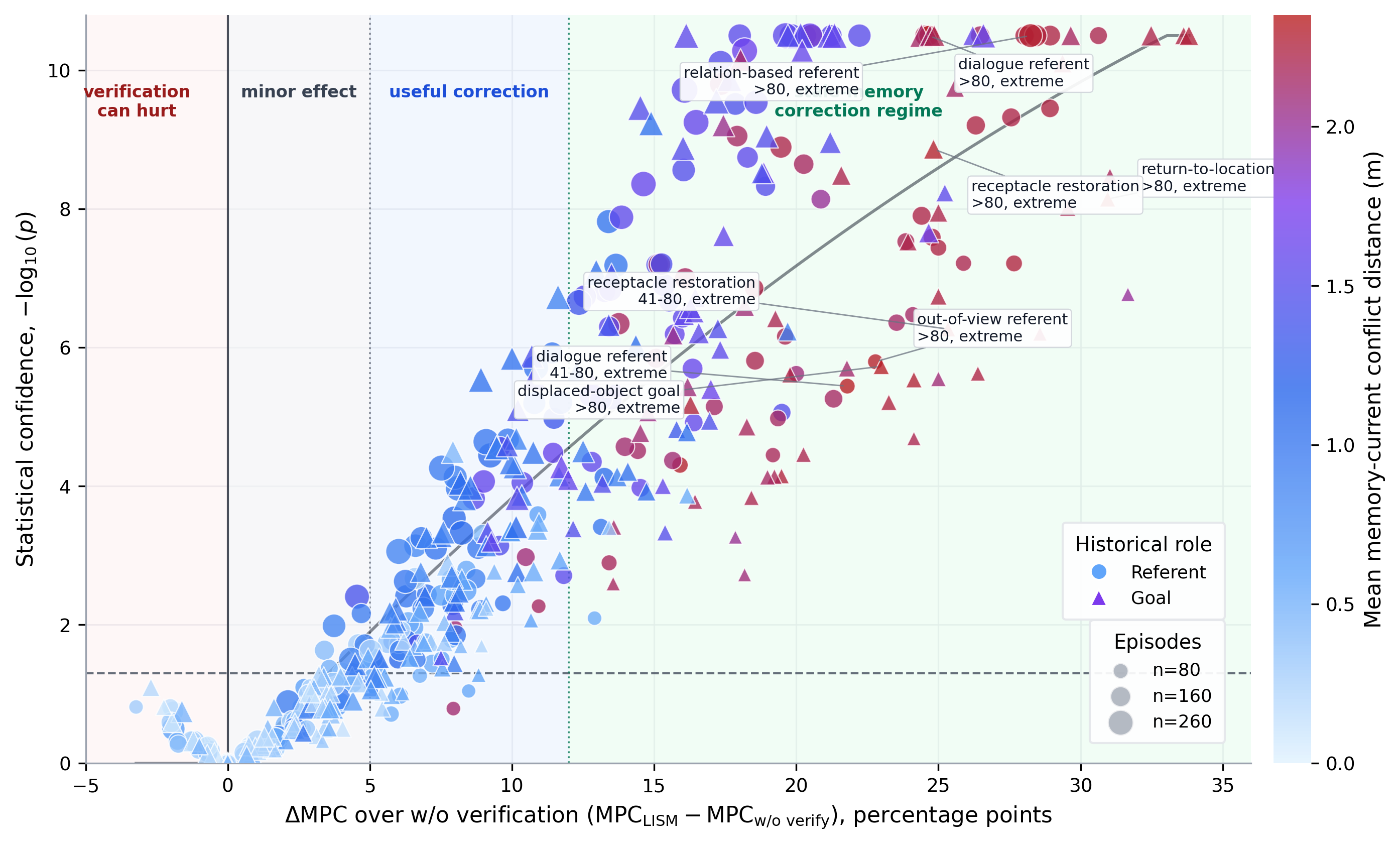}
    \caption{
    Memory--perception conflict volcano plot.
    Each point is a condition stratum grouped by role, instruction family, memory age, occlusion level, and conflict level.
    The $x$-axis shows the MPC gain of full LISM over the variant without memory--perception verification, and the $y$-axis shows the statistical confidence of the gain.
    Color encodes the average distance between the recalled historical state and the current object state, and point size encodes the number of episodes.
    High-conflict strata concentrate in the upper-right region, showing that verification is most beneficial when stale historical memory would otherwise be executed.
    }
    \label{fig:memory_perception_conflict_volcano}
\end{figure*}

For each historical-reference episode, we compute the memory--perception conflict as
\begin{equation}
    d_{\mathrm{conflict}}
    =
    \left\|
    \boldsymbol\mu_{\hat j}^{t}
    -
    \boldsymbol\mu_{\hat j}^{\hat s}
    \right\|_2 ,
\end{equation}
where $\boldsymbol\mu_{\hat j}^{t}$ is the current estimated object state and $\boldsymbol\mu_{\hat j}^{\hat s}$ is the retrieved historical state.
We stratify episodes by grounding role, instruction family, memory age, occlusion level, and conflict level.
For each stratum $b$, we compare full LISM against the variant without memory--perception verification and report
\begin{equation}
    \Delta\mathrm{MPC}_b
    =
    \mathrm{MPC}_b^{\mathrm{LISM}}
    -
    \mathrm{MPC}_b^{\mathrm{w/o\;verify}} .
\end{equation}
The volcano plot in Fig.~\ref{fig:memory_perception_conflict_volcano} places each stratum by effect size $\Delta\mathrm{MPC}_b$ and statistical confidence $-\log_{10}(p_b)$, where $p_b$ is computed by a paired test over episodes in the same stratum.
Point color denotes the average memory--perception conflict, point size denotes the number of episodes, and marker shape denotes whether the historical phrase functions as a \textsc{Referent} or \textsc{Goal}.

As shown in Fig.~\ref{fig:memory_perception_conflict_volcano}, verification provides little benefit when the historical and current states are nearly consistent, with only a small average MPC gain in low-conflict strata.
However, the effect grows sharply as memory--perception conflict increases.
In high-conflict strata, full LISM improves MPC by over 18 points on average and almost all such strata are statistically significant.
The largest gains appear in displaced-object goals, return-to-location commands, and relocated referent cases, where executing memory without checking current perception often leads to stale-location actions.
The pattern localizes verification's benefit to the stale-memory failure mode for which it was designed.
A small number of high-conflict points remain near the non-significant region; in these cases, upstream retrieval or role assignment is already wrong, and current-scene verification alone cannot recover the correct action.

\end{document}